\PassOptionsToPackage{table}{xcolor}
\documentclass{article}
\usepackage{iclr2027_conference,times}
\usepackage[utf8]{inputenc}
\usepackage[T1]{fontenc}
\usepackage{amsmath,amssymb,amsfonts,amsthm}
\usepackage{graphicx,booktabs,multirow,array,longtable}
\usepackage[table]{xcolor}
\usepackage{subcaption,enumitem,algorithm,algorithmic,placeins}
\usepackage{microtype}
\usepackage{hyperref,url}
\makeatletter
\@ifundefined{insert@pcolumn}{\let\insert@pcolumn\insert@column}{}
\makeatother
\hypersetup{pdftitle={CABM: Efficient Concept Augmentation for Interpretable Deep Models},pdfauthor={}}
\newtheorem{theorem}{Theorem}
\newtheorem{proposition}{Proposition}

\theoremstyle{remark}\newtheorem{remark}{Remark}

\title{CABM: Efficient Concept Augmentation\\for Interpretable Deep Models}

\author{
Hongbin Lin$^{1}$, Xinyue Xu$^{2}$, Juangui Xu$^{3}$, Ziye Chen$^{1}$, Yi Lu$^{1}$, Lijie Hu$^{4}$\thanks{Correspondence to lijie.hu@mbzuai.ac.ae} \\
$^{1}$The Hong Kong University of Science and Technology (Guangzhou) \\
$^{2}$The Chinese University of Hong Kong \\
$^{3}$CISPA Helmholtz Center for Information Security \\
$^{4}$Mohamed bin Zayed University of Artificial Intelligence \\
}

\iclrfinalcopy
\begin{document}
\maketitle
\begin{abstract}
Concept Bottleneck Models (CBMs) express predictions through human-understandable concepts, but their concept vocabulary is usually fixed after training. We present \textbf{Concept Augmentation in Bottleneck Models (CABM)}, a procedure for adding supplied concepts without iterative end-to-end retraining. CABM freezes the encoder and existing concept predictors, initializes the new predictors from concept-conditional feature statistics, and applies one EK-FAC-based curvature correction with an explicit update radius. The label head connects the added concepts to the existing task. We bound the local error relative to reoptimizing the appended concept block on the same frozen features and distinguish preserved old concept scores from changes in downstream intervention effects. Across five benchmarks, CABM achieves predictive performance close to full retraining with $10.8$--$61.5\times$ lower update time and a $1.21$--$1.53\times$ speedup over a matched converged frozen-feature probe in the original dataset averages. Larger CUB expansions, cross-concept statistics, and representation diagnostics further identify where the update saves computation, where structured curvature helps, and when additional optimization or feature adaptation is useful. Our code is available at https://github.com/HongbinLin3589/CABM
\end{abstract}

\section{Introduction}
\label{sec:intro}
Concept Bottleneck Models (CBMs)~\citep{koh2020concept} have recently become an attractive framework for interpretable learning in medical AI. By introducing a human-understandable concept layer between the inputs and the predictions, CBMs allow model decisions to be expressed through clinically meaningful features rather than opaque latent representations~\citep{gong2025concepts,hu2024towards}. This aligns well with medical practice, where diagnostic reasoning depends on observable attributes and requires transparent justification~\citep{wu2025concept,kopf2021latent}.

In real clinical workflows, medical knowledge evolves continuously as new diagnostic cues, risk factors, and biomarkers are uncovered through ongoing research and advances in imaging and testing technologies. As a result, some clinically relevant attributes may emerge after a CBM has already been deployed, meaning that its original concept set no longer fully captures the factors driving medical decision-making. For example, during the early stages of the COVID-19 pandemic, obesity was only later recognized as a key predictor of severe outcomes~\citep{sattar2020obesity}, and demographic characteristics such as age, gender, and ethnicity were subsequently identified as important determinants of infection risk~\citep{rozenfeld2020model}. A straightforward solution is to retrain the expanded CBM, but this is computationally costly and may change previously learned concept predictions, motivating more targeted updates for clinical workflows~\citep{wiens2019no,finlayson2021clinician}.

\begin{figure}[h]
    \centering
    \includegraphics[width=\linewidth,pagebox=cropbox]{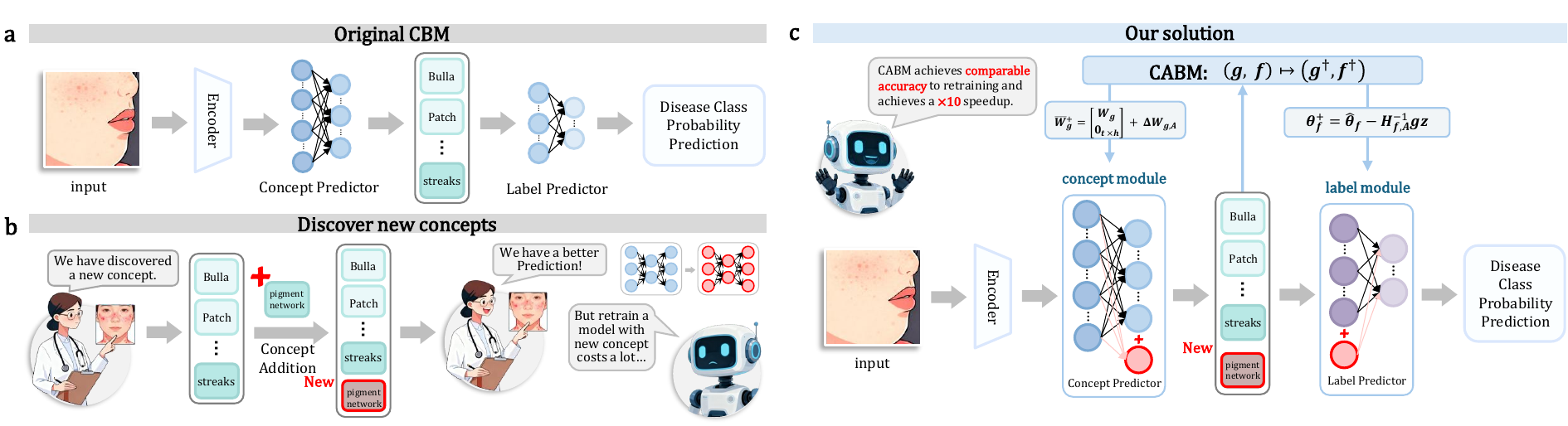}
    \caption{\textbf{Post-hoc concept addition in CBMs.}
    (a) Standard CBMs use a concept set specified at training time.
    (b) Newly available concepts motivate expansion of the bottleneck; full retraining can be costly.
    (c) CABM adds new concepts through localized updates, preserving existing concept scores with accuracy comparable to full retraining at lower update cost.}
    \label{fig:teaser}
    \vspace{-10pt}
\end{figure}

We study the problem of \textbf{post-hoc concept addition} (see details in Fig.~\ref{fig:teaser}) for CBMs in medical applications. Once a model has been trained on an initial set of $k$ clinical concepts, an important question is how to efficiently add newly discovered concepts while preserving interpretability and predictive performance. We consider a fixed downstream label space, with training inputs, task labels, and new concept annotations available. This setting complements label-efficient learning~\citep{oikarinen2023label,yuksekgonul2022post,lai2023faithful} and utility gap reduction~\citep{NEURIPS2023_555479a2,espinosa2022concept} by focusing on structural concept expansion after training. Addressing this goal raises several key challenges: \textit{(i)} The concept predictor needs to extend its output space, and the label predictor must adapt to higher-dimensional concept representations; \textit{(ii)} New concepts need to be integrated while preserving existing concept predictions and limiting changes in their downstream effects; \textit{(iii)} Finally, the update should reduce computation without sacrificing new-concept learning.

When the new concepts can be predicted from the pretrained features, concept addition can focus on the added predictors and their downstream connections rather than relearning the representation. We therefore investigate whether concept-conditional initialization allows a single local curvature correction to approach a fully optimized appended concept predictor on the same frozen features.

We propose \textbf{Concept Augmentation in Bottleneck Models (CABM)} to add supplied concepts without iterative end-to-end retraining. CABM freezes the encoder and old concept pathway, initializes the new predictors from concept-conditional feature statistics, and applies one radius-controlled EK-FAC correction~\citep{george2018fast}. The default softmax head updates only new connections; the ridge variant has an exact fixed-design solution. Old concept scores remain unchanged, while downstream intervention stability is evaluated separately. Across five benchmarks, including two medical datasets, CABM achieves accuracy close to retraining at lower update cost than retraining and a matched converged frozen-feature probe. Our contributions are:
\begin{itemize}[nosep,leftmargin=18pt]
    \item We study supplied-concept addition under a fixed label space, with an update that preserves the encoder and existing concept predictors.
    \item We propose \textbf{Concept Augmentation in Bottleneck Models (CABM)}, an efficient framework that combines concept-conditional initialization and localized second-order updates to expand both modules while preserving existing concept scores.
    \item We provide local approximation guarantees for the appended block and evaluate concept-set variation, large expansions, representation limits, and sequential intervention drift against matched alternatives.
\end{itemize}
\section{Related Work}
\label{sec:related}
\subsection{Dynamic and Continual Concept Bottleneck Models}
Concept Bottleneck Models (CBMs)~\citep{koh2020concept} provide interpretable decision pathways by predicting human-defined concepts before the final label, making them attractive for high-stakes and medical decision support~\citep{ahmad2018interpretable,yu2018artificial,rudin2019stop,hueditable}. However, standard CBMs assume a fixed concept vocabulary, whereas clinical knowledge evolves~\citep{sattar2020obesity,wiens2019no,finlayson2021clinician}. Recent work relaxes this assumption through post-hoc or open-vocabulary CBMs~\citep{yuksekgonul2022post,oikarinen2023label,yang2023language,tan2024explain}, editable or controllable CBMs~\citep{hueditable,lin2026controllable}, and continual CBMs~\citep{lai2025learning,yu2025language,javadi2026cicbm}. Res-CBM~\citep{shang2024incremental} learns residual vectors and discovers missing concepts from a candidate bank. CABM instead incorporates supplied concepts and annotations after training. CONCIL~\citep{lai2025learning} supports concept and class expansion through recursive linear-regression updates on a frozen backbone. CABM retains a binary-cross-entropy concept objective and a default softmax head, using a local correction while keeping the old concept pathway fixed. We study the accuracy--cost trade-off of this addition procedure with a fixed label space and preserved old concept scores.

\subsection{Model Editing and Influence-Based Updates}
Model editing methods update model behavior through lightweight parameter modifications~\citep{meng2022locating,mitchell2022memory,meng2023mass,mazzia2024survey}. Influence functions~\citep{koh2017understanding,robins2017higher,guo2021fastif} estimate parameter changes induced by small objective perturbations, and scalable curvature approximations such as K-FAC and EK-FAC~\citep{martens2015optimizing,george2018fast} make second-order updates tractable. Editable CBMs~\citep{hueditable} already apply influence-based edits and EK-FAC to CBMs. Their concept-level development addresses removal and notes insertion as a possible extension, without giving a concrete addition procedure. Addition requires initial values for new parameters. CABM specifies this initialization, an objective for the added block, and an update of its downstream connections while freezing the encoder and old concept predictors. The adapted insertion comparison is reported in Appendix~\ref{rev:ecbm_add}. Alternative solvers include dense curvature, Hessian-vector products, and L-BFGS; MesaNet~\citep{vonoswald2026mesanet} and Gated KalmaNet~\citep{peng2026gatedkalmanet} illustrate iterative local solves in sequence models. EK-FAC is a practical choice.

\subsection{Medical AI and Semantic Preservation}
Clinical AI systems require not only high average accuracy, but also stable and auditable reasoning after deployment. Guidelines and deployment studies emphasize that healthcare models must be monitored under dataset shift, integrated into clinical workflows, and updated without undermining trust or safety~\citep{wiens2019no,finlayson2021clinician,lekadir2025future}. For interpretable medical models, this requirement is stronger: a concept such as \emph{ulcer}, \emph{pigment network}, or \emph{vascular structures} should retain its clinical meaning after a model update unless clinicians explicitly redefine it. CABM is designed around this semantic-preservation principle by freezing the old concept pathway and applying a localized, trust-region-controlled update to newly added concept blocks.

\section{Preliminaries}
\label{sec:prelim}

\subsection{Concept Bottleneck Models and Concept Addition}
A Concept Bottleneck Model (CBM)~\citep{koh2020concept} decomposes prediction into two stages:
a concept predictor $g:\mathbb{R}^{d_i}\rightarrow\mathbb{R}^{k}$ maps an input $x$ to $k$ human-understandable concepts, and a label predictor $f:\mathbb{R}^{k}\rightarrow\mathbb{R}^{d_o}$ maps these concepts to the target label.
Given a trained CBM $(g,f)$ with concept vector $c\in\mathbb{R}^{k}$, post-hoc concept addition aims to insert $t$ newly discovered concepts after deployment:
\begin{align}
    g^{+}: \mathbb{R}^{d_i} \rightarrow \mathbb{R}^{k+t},
    \qquad
    f^{+}: \mathbb{R}^{k+t} \rightarrow \mathbb{R}^{d_o}.
\end{align}
A naive solution is to retrain the expanded model $(g^{+},f^{+})$ from scratch.
This is computationally expensive and may change the behavior of old concepts and old concept--label relations.

We distinguish this setting from continual learning.
Continual learning usually receives a sequence of tasks or classes and optimizes the model repeatedly to balance plasticity and forgetting.
In our problem, the old task and label space are fixed; only the concept space is structurally expanded.
A desirable update preserves old concept predictions, $g^{+}(x)_{1:k}\approx g(x)_{1:k}$, while maintaining stable downstream effects of old concepts. CABM preserves the first property exactly by construction and evaluates the second through intervention diagnostics.

\subsection{Influence Functions for Local Parameter Updates}
Influence functions estimate how the optimum of a model changes under a small perturbation to the training objective~\citep{koh2017understanding}.
Let $\hat{\theta}$ minimize $L(\theta)=n^{-1}\sum_{i=1}^{n}\ell(x_i,\theta)$ and consider the perturbed objective $L_{\epsilon}(\theta)=L(\theta)+\epsilon\Delta L(\theta)$.
If $\hat{\theta}_{\epsilon}$ minimizes $L_{\epsilon}$, differentiating the stationarity condition around $\epsilon=0$ gives
\begin{align}
    \frac{d\hat{\theta}_{\epsilon}}{d\epsilon}\Big|_{\epsilon=0}
    =
    -H_{\hat{\theta}}^{-1}\nabla_{\theta}\Delta L(\hat{\theta}),
\end{align}
where the Hessian $H_{\hat{\theta}}=\nabla_{\theta}^{2}L(\hat{\theta})$ is assumed invertible at the original optimum.
This expression gives a curvature-corrected estimate of how parameters should move without full retraining.

In CABM, this influence perspective motivates curvature-corrected updates to the appended concept block and the corresponding label-head block.
We formulate the finite update directly on the appended-block objective, with the encoder and old concept pathway fixed.
This block-localized formulation is the basis for efficient concept expansion and exact preservation of old concept outputs; its local approximation guarantee is stated in Section~\ref{sec:theory}.

\section{Concept Augmentation in Bottleneck Models (CABM)}
\label{sec:method}

\begin{figure*}[ht]
    \centering
    \includegraphics[width=\linewidth,pagebox=cropbox]{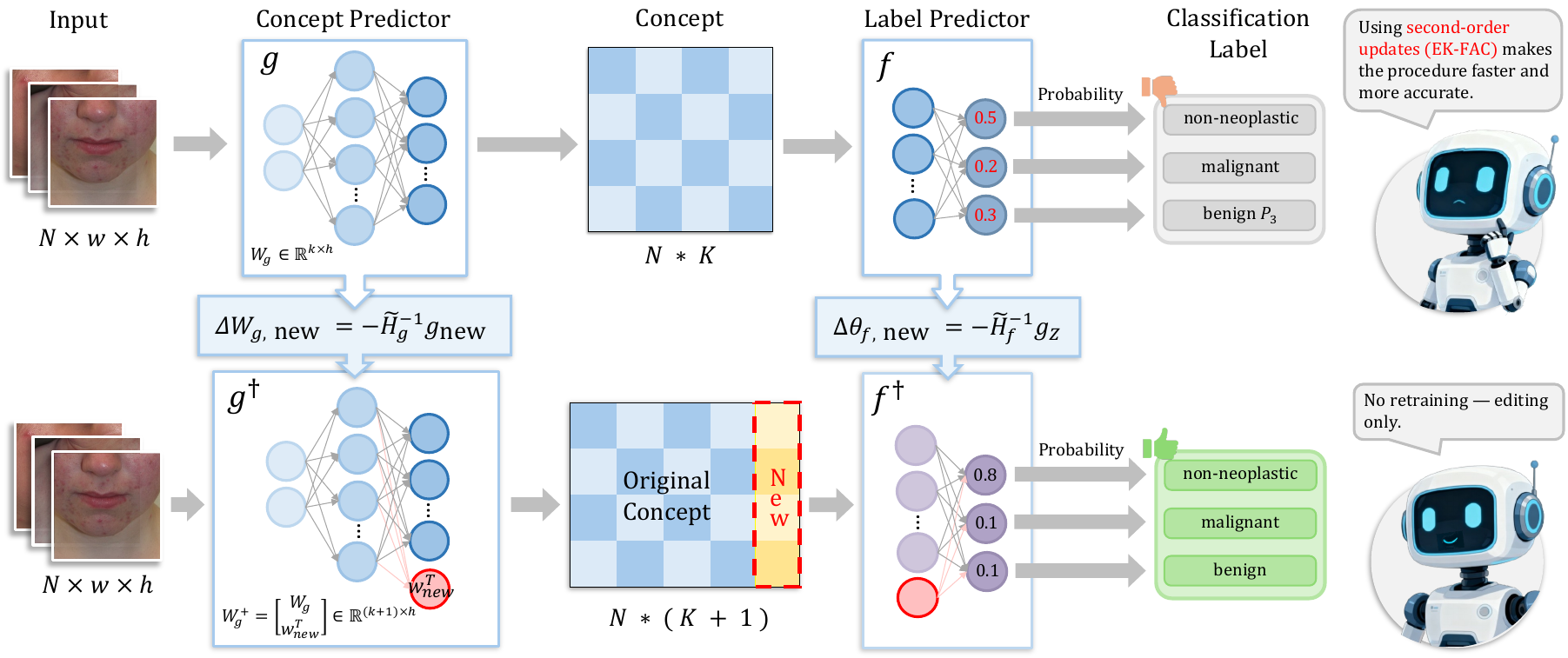}
    \caption{\textbf{CABM with the default softmax head.}
    Concept-conditional statistics initialize the added predictors. Separate curvature corrections update the new concept block and its classification connections. The encoder, old predictors, and old classification weights and bias stay fixed.}
    \label{fig:method}
\end{figure*}

Fig.~\ref{fig:method} provides an overview of the CABM workflow. Consider a trained Concept Bottleneck Model (CBM) trained on a dataset $\mathcal{D}=\{(x_i,c_i,y_i)\}_{i=1}^n$, with concept labels $c_i\!\in\!\{0,1\}^k$ and target $y_i$. The training objective is given by:
\begin{align}
    \min_{g,f} \mathcal{L}(\theta) = \sum_{i=1}^n \Big( L_C(g(x_i),c_i) + L_Y(f(g(x_i)),y_i) \Big),
\end{align}
where $L_C$ and $L_Y$ denote the concept and label losses, respectively.

\subsection{Concept Addition Formulation}

We address the problem of extending a trained CBM from $k$ to $k{+}t$ concepts. Instead of retraining the expanded model $(g^{+},f^{+})$ from scratch, we derive a lightweight update rule $(g,f)\mapsto(g^{\dagger},f^{\dagger})$. Our goal is to incorporate new concepts via a single curvature-corrected step while retaining the encoder and old concept pathway.

The frozen representation must support prediction of the new concepts: editing the readout cannot recover information absent from $\phi(x)$. Poor performance may also reflect limited readout capacity or an inaccurate local update. Matched probes and encoder-adaptation references help distinguish these cases in our representation diagnostics.

\subsection{Concept Predictor Update via Influence Functions}

To accommodate new concepts, we append a block $u_{\mathcal A}(x)=W_{\mathcal A}\bar\phi(x)$ to $g$, where $\bar\phi(x)=[\phi(x)^\top,1]^\top$ includes the bias. For binary concepts, $W_{\mathcal A}\in\mathbb R^{t\times(h+1)}$ with a sigmoid readout; embedding variants can have greater editable width (Appendix~\ref{app:ekfac_deriv}). On fixed features, the objective is
\begin{align}
    J_{\mathcal A}(W)=\frac1n\sum_{i=1}^n\ell_{\mathcal A}(W\bar\phi_i,\tilde c_{i,\mathcal A})+R_{\mathcal A}(W),
    \label{eq:appended_objective}
\end{align}
where $R_{\mathcal A}$ is explicit regularization. Let $G_{\mathcal A}=\nabla_WJ_{\mathcal A}(W_{\mathcal A}^{(0)})$. Motivated by influence functions~\citep{koh2017understanding}, CABM approximates the quadratic-model step $-H_0^{-1}\operatorname{vec}(G_{\mathcal A})$, where $H_0$ is the appended-objective Hessian at initialization.

\textbf{Tractable Approximation via EK-FAC.}
We use Eigenvalue-corrected Kronecker-Factored Approximate Curvature (EK-FAC)~\citep{george2018fast}. With $s_i=\nabla_{u_{\mathcal A}}\ell_{\mathcal A,i}$, define $D=n^{-1}\sum_i\bar\phi_i\bar\phi_i^\top$ and $B=n^{-1}\sum_i s_is_i^\top$. K-FAC~\citep{martens2015optimizing} uses $D\otimes B$; EK-FAC corrects its spectrum in the factor eigenbases $Q_D,Q_B$:
\begin{align}
    M_i=Q_B^\top s_i\bar\phi_i^\top Q_D,\qquad
    \Lambda^*=\frac1n\sum_i M_i\odot M_i.
    \label{eq:ekfac_eigenvalues}
\end{align}
This approximates the empirical Fisher, which generally differs from the loss Hessian. For $R_{\mathcal A}(W)=\rho\|W\|_F^2/2$, including $\rho=0$, the update is
\begin{align}
    \Delta W_{\mathcal A}^{\rm raw}
    =-Q_B\!\left[(Q_B^\top G_{\mathcal A}Q_D)\oslash(\Lambda^*+\rho+\lambda)\right]Q_D^\top.
    \label{eq:ekfac_update}
\end{align}
Numerical damping $\lambda$ is distinct from objective regularization $\rho$; other regularizers enter the solve separately. We enforce the update radius explicitly:
\begin{align}
    \Delta W_{\mathcal A}=\beta_g\Delta W_{\mathcal A}^{\rm raw},\quad
    \beta_g=\min\!\left\{1,\frac{r_g}{\|\Delta W_{\mathcal A}^{\rm raw}\|_F}\right\},\quad
    W_{\mathcal A}^{\dagger}=W_{\mathcal A}^{(0)}+\Delta W_{\mathcal A},
    \label{eq:radial_clip}
\end{align}
with $\beta_g=1$ for a zero step. Factorization and implementation details appear in Appendix~\ref{app:ekfac_deriv}.

\subsection{Label Predictor Adaptation}

Following the concept update, the label predictor $f$ must adapt to the expanded input dimension. Let $C\in\mathbb R^{n\times d_C}$ and $Z\in\mathbb R^{n\times d_A}$ denote the original and new head inputs; $d_C=k,d_A=t$ for scalar concepts.

\textbf{Linear/Ridge Head.} For a ridge regression head, the optimization problem $\min_V\|[C\ Z]V-Y\|_F^2/(2n)+\rho\|V\|_F^2/2$, with $\rho>0$, admits a closed-form solution. We reuse the original factorization through the Schur complement.

\begin{proposition}[Efficient Ridge Update]
Define $A=C^\top C/n+\rho I$, $U=C^\top Z/n$, $T=Z^\top Z/n+\rho I$, and $S=T-U^\top A^{-1}U$. The augmented solution is
\begin{align}
    V_A&=S^{-1}(Z^\top Y/n-U^\top A^{-1}C^\top Y/n),\nonumber\\
    V_C&=A^{-1}(C^\top Y/n-UV_A).
    \label{eq:ridge_schur}
\end{align}
\end{proposition}

\begin{remark}
After forming the new Gram blocks, the additional factorization cost is $O(d_C^2d_A+d_Cd_A^2+d_A^3)$. This exact fixed-design solution reoptimizes both old and new head coefficients; the derivation and data-dependent costs are in Appendix~\ref{app:label_deriv}.
\end{remark}

\textbf{Softmax Head.} Our default head predicts $\operatorname{softmax}(V_C^\top c+V_A^\top z+b)$. We retain $V_C,b$, initialize $V_A=0$, and use the label block's own EK-FAC factors for one damped curvature-corrected step, radially clipped to radius $r_f$.

\subsection{Initialization with Concept-Conditional Priors}

Standard initialization (e.g., random or zero) can require a larger correction. For each binary concept $a$, our prior-informed initialization is
\begin{align}
    w_a^{(0)}=\alpha(\mu_{a,1}-\mu_{a,0}),\qquad
    b_a^{(0)}=\log\frac{\pi_a}{1-\pi_a},
    \label{eq:concept_init}
\end{align}
where $\mu_{a,b}=\mathbb E[\phi(x)\mid\tilde c_a=b]$ and $\pi_a=\Pr(\tilde c_a=1)$ are estimated on training data, with both groups present. This centroid-difference warm start uses concept presence and absence, with a prevalence bias, and is evaluated in the initialization ablation.

For $\alpha>0$, let $z_a^{(0)}(x)=(w_a^{(0)})^\top\phi(x)+b_a^{(0)}$ be the initial logit. Its empirical mean gap is
\begin{equation*}
    \mathbb E_{\rm tr}[z_a^{(0)}\mid\tilde c_a=1]
    -\mathbb E_{\rm tr}[z_a^{(0)}\mid\tilde c_a=0]
    =\alpha\|\mu_{a,1}-\mu_{a,0}\|_2^2.
\end{equation*}
Thus, distinct feature means give a positive mean score gap before the correction, while the bias accounts for concept prevalence. These statistics provide a starting point for the finite update. Theorem~\ref{thm:if_approx} shows how the initial gradient enters its local approximation error.

\section{Theoretical Analysis of Concept Addition}
\label{sec:theory}

We analyze approximation accuracy against a matched optimum of $J_{\mathcal A}$ on the same fixed features and with the same regularization, followed by semantic stability.

\subsection{Approximation Guarantee}

\begin{theorem}[Local Approximation Error Bound]
\label{thm:if_approx}
Let $\vartheta=\operatorname{vec}W_{\mathcal A}$. Suppose $J_{\mathcal A}$ is $\mu$-strongly convex with an $M$-Lipschitz Hessian on a convex neighborhood containing initialization $\vartheta_0$ and stationary point $\vartheta^*$. Write $g=\nabla J_{\mathcal A}(\vartheta_0)$, $H_0=\nabla^2J_{\mathcal A}(\vartheta_0)$, and $\Delta^{\rm raw}=-Pg$, where $P$ is CABM's damped inverse-curvature operator. If $\|P-H_0^{-1}\|_2\le\delta$, the clipped step $\Delta$ satisfies
\begin{align}
    \|\vartheta_0+\Delta-\vartheta^*\|_2
    \le\delta\|g\|_2+\frac{M}{2\mu^3}\|g\|_2^2
    +\|\Delta-\Delta^{\rm raw}\|_2.
    \label{eq:local_bound}
\end{align}
\end{theorem}
The bound separates curvature approximation, local linearization, and clipping error. This guarantee concerns the appended concept block, not unrestricted retraining or the label head. Here $\delta$ includes empirical-Fisher/Hessian mismatch, EK-FAC approximation, and damping. Appendix~\ref{app:theory_consistency} gives the proof.

\subsection{Stability and Semantic Fidelity}

Fixing the encoder and old concept pathway preserves $g^{\dagger}(x)_{1:k}=g(x)_{1:k}$ exactly. We further characterize local model error and downstream intervention stability.

\begin{proposition}[Decoupling and Stability]
\label{thm:stability}
For an $M$-Lipschitz Hessian on the radius-$r_g$ ball and $\|\widetilde H-H_0\|_2\le\epsilon_H$, define $q(\Delta)=J_{\mathcal A}(\vartheta_0)+g^\top\Delta+\tfrac12\Delta^\top\widetilde H\Delta$. Every $\|\Delta\|_2\le r_g$ satisfies
\begin{align}
    |J_{\mathcal A}(\vartheta_0+\Delta)-q(\Delta)|
    \le\tfrac12\epsilon_Hr_g^2+\tfrac M6r_g^3.
    \label{eq:model_error}
\end{align}
For the default softmax head with fixed $V_C,b$ and $\|V_A\|_F\le r_f$, let $I_j(V_A)$ be the label-probability difference when old concept $j$ is set to one versus zero, holding other inputs, including $z$, fixed. Then $\|I_j(V_A)-I_j(0)\|_2\le\|z\|_2r_f$.
\end{proposition}
The intervention bound concerns the frozen-old-coefficient softmax update. Proofs and the distinction from ridge are in Appendix~\ref{app:stability_consistency}.

\section{Experiments}
\label{exper}

We evaluate predictive performance, update cost, preservation of old concepts,
and the conditions under which a single curvature correction is effective.
The additional comparisons separate the choice of concept solver from encoder
training and classification-head optimization.

\subsection{Experimental Setup}
\label{exper_setup}

We use SkinCon~\citep{daneshjou2022skincon}, Derm7pt~\citep{kawahara2018seven},
CUB-200-2011~\citep{wah2011caltech}, CelebA~\citep{liu2015deep}, and
AwA2~\citep{xian2018zero}. The original protocols cover single-concept
leave-one-out addition on SkinCon and Derm7pt, semantic-group addition on CUB,
two-concept addition on CelebA, and 5/10/15-concept addition on AwA2.
On CUB, the held-out group's prediction units and concept-label losses are
absent during base-model training. A pretrained encoder and the remaining
task and concept supervision can still provide features for that group.
All methods within a comparison use matched base models and data splits.
Appendix~\ref{supply:dataset} gives the dataset and training details.

The baselines include full retraining, FastIF~\citep{guo2021fastif}, Partial-FT,
DER++~\citep{buzzega2020dark}, CONCIL~\citep{lai2025learning},
CLG-CBM~\citep{yu2025language}, and CI-CBM~\citep{javadi2026cicbm}.
Converged Probe-LR optimizes the same regularized appended-concept objective
on the same frozen features with L-BFGS, then uses the same head update.
The default softmax update changes only newly added classification weights.
Where we additionally refit the full classification head, all compared methods
use the same head objective and the reported time includes this extra step.

We report label accuracy $L$, all-concept accuracy $C$, new-concept accuracy
$C_{\mathrm{new}}$, and update time $T$. In the original dataset averages,
$C$ covers all available outputs and thresholds are recalibrated on validation
data for SkinCon, Derm7pt, CUB, and AwA2. The large-expansion and
representation-quality diagnostics use a fixed threshold of $0.5$ and report new concepts separately.
We distinguish SD across seeds from SD across concept sets after seed averaging.

\subsection{Predictive Performance and Variation Across Concepts}
\label{sec:main_results}

\begin{table*}[t]
\centering
\caption{
Overall concept addition performance averaged over all addition settings within each dataset.
$L$ denotes label accuracy (\%), $C$ denotes concept accuracy (\%), and $T$ denotes runtime in seconds.
CABM achieves comparable predictive accuracy with lower update time; the matched Probe-LR comparison isolates the gain under frozen features.
Detailed per-concept and per-group results are reported in Appendix~\ref{app:more_results} and Appendix~\ref{app:additional_results}.
}
\label{tab:overall_main_results}
\resizebox{\linewidth}{!}{%
\scriptsize
\setlength{\tabcolsep}{2.6pt}
\begin{tabular}{l|ccc|ccc|ccc|ccc|ccc}
\toprule
\multirow{2}{*}{\textbf{Method}} 
& \multicolumn{3}{c|}{\textbf{SkinCon}} 
& \multicolumn{3}{c|}{\textbf{Derm7pt}} 
& \multicolumn{3}{c|}{\textbf{CUB}} 
& \multicolumn{3}{c|}{\textbf{CelebA}} 
& \multicolumn{3}{c}{\textbf{AwA2}} \\
\cmidrule(lr){2-4}
\cmidrule(lr){5-7}
\cmidrule(lr){8-10}
\cmidrule(lr){11-13}
\cmidrule(lr){14-16}
& $L$ & $C$ & $T$ 
& $L$ & $C$ & $T$ 
& $L$ & $C$ & $T$ 
& $L$ & $C$ & $T$ 
& $L$ & $C$ & $T$ \\
\midrule
Original Base 
& 72.97 & 88.77 & 0.0
& 80.24 & 74.45 & 0.0
& 79.17 & 96.55 & 0.0
& 41.91 & 51.08 & 0.0
& 89.78 & 97.50 & 0.0 \\

Retraining 
& \underline{72.99} & 87.79 & 346.1 
& 80.23 & 74.70 & 343.0 
& \textbf{81.35} & \textbf{96.72} & 11931 
& 42.78 & 53.54 & 1452
& \textbf{90.20} & \underline{97.61} & 7196 \\

FastIF 
& 70.74 & 86.59 & 65.4 
& 78.04 & 72.41 & 59.2 
& 79.77 & 96.05 & 377 
& 42.44 & 52.75 & \underline{69.4} 
& 89.89 & 97.21 & 806.2 \\

Partial-FT 
& 71.79 & 86.97 & 124.7 
& 78.49 & 72.95 & 114.0 
& 80.28 & 96.32 & 717 
& 42.66 & 53.29 & 892.3 
& 89.96 & 94.92 & 4183 \\

DER++ 
& 72.45 & 87.50 & 315.2 
& 79.31 & 73.58 & 289.4
& 80.86 & 96.44 & 2210
& 42.69 & 53.32 & 1214 
& 89.97 & 97.28 & 5773 \\

CONCIL 
& 72.91 & 88.10 & 242.8 
& 80.08 & 74.16 & 226.7
& 81.12 & 96.58 & 1760
& 42.82 & 53.92 & 1108 
& 90.13 & 97.50 & 5559 \\

CLG-CBM 
& 72.87 & 88.94 & 211.6
& 80.50 & 74.78 & 253.0
& 81.16 & 96.63 & 2395
& 43.03 & 53.56 & 890.6
& 90.11 & 97.47 & 3815 \\

CI-CBM 
& 72.93 & 88.20 & 236.4
& 80.22 & 74.38 & 198.5
& 81.22 & 96.66 & 2653
& 43.28 & 55.10 & 965.9
& 90.14 & \textbf{97.62} & 3221 \\

Probe-LR
& 72.95 & \underline{89.31} & \underline{49.20}
& \textbf{80.81} & \textbf{75.25} & \underline{39.08}
& 81.09 & 96.28 & \underline{289}
& \underline{43.40} & \underline{56.17} & 70.11
& 90.05 & 97.32 & \underline{476.5} \\

\rowcolor{blue!10}
CABM 
& \textbf{73.01} & \textbf{89.33} & \textbf{32.15} 
& \underline{80.55} & \underline{74.96} & \textbf{27.7} 
& \underline{81.34} & \underline{96.70} & \textbf{194} 
& \textbf{43.66} & \textbf{56.77} & \textbf{46.8} 
& \underline{90.15} & 97.53 & \textbf{395.3} \\
\bottomrule
\end{tabular}%
}
\vspace{-5pt}
\end{table*}

Table~\ref{tab:overall_main_results} shows performance close to full retraining
with lower update cost. CABM reaches $81.34\%$ label accuracy on CUB versus
$81.35\%$ for retraining, and $90.15\%$ on AwA2 versus $90.20\%$.
The speedup is $10.8$--$61.5\times$ over retraining and $1.21$--$1.53\times$
over the matched frozen-feature Probe-LR. The latter comparison isolates the
added-concept solver; the former also includes the saving from freezing the
encoder. CABM also matches or exceeds most continual-learning baselines in
mean accuracy at lower update time.

\paragraph{Variation across concept choices.}
Repeated seeds and different concept sets are separate sources of variation.
We first average seeds within each setting, then summarize the setting means
(Appendix~\ref{rev:setting_variation}). Across the three CUB semantic groups,
label accuracy is $81.34\pm0.642\%$ for CABM and $81.35\pm0.777\%$ for
retraining. Across the 22 SkinCon additions it is $73.01\pm0.395\%$ and
$72.99\pm0.352\%$, respectively. These across-setting SDs complement the
per-setting seed SDs in Appendix~\ref{app:more_results}; the primary benefit
is similar predictive performance at substantially lower update cost.

\subsection{Large Concept Expansions and Curvature Choice}
\label{sec:large_expansion}

We add 80 concepts to a 32-concept CUB base, or 64 to a 48-concept base, in
batches of eight. The encoder and learned concept predictors stay frozen.
All methods use an additional final full classification-head refit.
Table~\ref{tab:revision_large_main} reports three base seeds with one insertion
order per seed. The timing includes feature extraction, the preceding edits,
and the final refit, with hyperparameters already selected.

\begin{table}[t]
\centering
\caption{Large CUB expansions with a common final full-head refit.
Accuracy is in percent; $T_{\rm img}$ includes feature extraction (seconds).
$^*$Diagonal in $32\!\to\!112$ replaces curvature with the other settings
matched; in $48\!\to\!112$, Diagonal and CABM are independently tuned.}
\label{tab:revision_large_main}
\small
\setlength{\tabcolsep}{7pt}
\begin{tabular}{llrrrr}
\toprule
Expansion & Method & $L\uparrow$ & $C_{\rm new}\uparrow$ & $T_{\rm img}\downarrow$ & Speedup \\
\midrule
$32\!\to\!112$ & CABM & 79.08 & 95.49 & 252.47 & $1.60\times$ \\
& Probe-LR & 78.59 & 95.00 & 402.80 & $1.00\times$ \\
& Diagonal$^*$ & 78.67 & 95.24 & 236.21 & $1.71\times$ \\
\midrule
$48\!\to\!112$ & CABM & 80.05 & 95.90 & 241.55 & $1.39\times$ \\
& Probe-LR & 79.88 & 95.68 & 335.99 & $1.00\times$ \\
& Diagonal & 78.72 & 94.67 & 228.94 & $1.47\times$ \\
\bottomrule
\end{tabular}
\end{table}

\paragraph{Where the time is saved.}
For $32\!\to\!112$, concept fitting takes $35.54$ seconds with CABM versus
$203.21$ with Probe-LR, a $5.72\times$ reduction in this component.
For $48\!\to\!112$, the corresponding times are $35.88$ and $134.13$ seconds
($3.74\times$). Shared feature and head costs reduce the whole-update ratios
to $1.60\times$ and $1.39\times$. From the same 32-concept base, the total
speedup grows from $0.99\times$ at eight added concepts to $1.60\times$ at
80, showing that the benefit depends on edit size.
Appendix~\ref{rev:large_expansion} reports the full curve and cached costs.
Image-based time covers feature extraction, initialization and fitting of
the new concept predictors, all intermediate head updates, and the final
full-head refit. Cached time starts from the same frozen features and measures
the remaining update steps.

\paragraph{When structured curvature helps.}
Diagonal is competitive in small edits (Appendix~\ref{app:rb_curvature}).
For $48\!\to\!112$, both methods search 60 candidates per batch.
EK-FAC improves label accuracy by $1.33$ points and new-concept accuracy by
$1.23$ points over Diagonal, at an additional $12.61$ seconds of image-based
update time. Matched-scope diagnostics also assess the update itself. On SkinCon,
the normalized distance to the converged added-block solution is $0.0217$
for EK-FAC and $0.0486$ for Diagonal; the relative objective gaps are $0.0029$
and $0.0081$ (Appendix~\ref{app:rb_solution_gap}). These measurements assess optimization on common features and a shared
regularized objective, separately from test accuracy.

\subsection{Representation Quality and Failure Diagnostics}
\label{sec:representation}

We use an ImageNet-pretrained Inception-v3 and hold out the same six CUB
wing-color concepts. The early checkpoint is at epoch 10 and the selected
mature checkpoint at epoch 170, both trained without those concept labels.
The adapted reference starts from the early checkpoint and receives the new
concept supervision while allowing the encoder to change. We then freeze each
encoder and fit CABM, a converged linear probe, and a nonlinear MLP probe.
The diagnostic uses one base-model seed; all methods within a condition share
the same features and data split.

\begin{table}[t]
\centering
\caption{New-concept accuracy (\%) on the same six wing-color concepts,
with threshold $0.5$. The adapted encoder is a reference that allows feature
learning. Full metrics and the additional head-refit results are in
Appendix~\ref{rev:representation}.}
\label{tab:revision_repr_main}
\small
\setlength{\tabcolsep}{12pt}
\begin{tabular}{lrrr}
\toprule
Encoder & CABM & Linear Probe-LR & Nonlinear MLP \\
\midrule
Early (epoch 10) & 94.23 & 94.43 & 94.25 \\
Mature (epoch 170) & 95.31 & 95.98 & 95.81 \\
Adapted from early & 95.67 & 96.23 & 96.11 \\
\bottomrule
\end{tabular}
\end{table}

The linear probe improves from $94.43\%$ to $95.98\%$ on mature features
and $96.23\%$ after adaptation. CABM remains within $0.20$--$0.67$ points
of that reference in these conditions. This comparison separates the effect
of changing features from the gap left by a single concept update.
Holding out annotations does not imply that pretraining contains no useful
information about a concept.

We also restrict the new readout to 64, 16, or four training-set PCA components,
with centered full features as a control. The old concept pathway retains
its full features. One validation subset selects settings; a disjoint subset
checks CABM, then the converged linear probe, then the MLP against a target
balanced accuracy. If none reaches it, the representation is flagged for
review. Across 48 concept-condition observations, the $85\%$ target accepts
31 cases and all 31 meet the target on test; at $95\%$, neither of the two
accepted cases meets the test target. These outcomes and the other targets
are reported in Appendix~\ref{rev:routing}. The test distinguishes further
optimization, a more flexible readout, and a need to change the available
features; it is a controlled feature-access diagnostic rather than a test of
unseen semantic domains.

\subsection{Preservation, Medical Contribution, and Ablations}
\label{sec:ablation}

\begin{figure*}[t]
    \centering
    \captionsetup[sub]{font=footnotesize,justification=centering}

    \begin{minipage}[t]{0.60\linewidth}
        \vspace{0pt}
        \centering
        \resizebox{\linewidth}{!}{%
        \scriptsize
        \setlength{\tabcolsep}{4pt}
        \begin{tabular}{l|ccc}
        \toprule
        \textbf{Method} & \textbf{Concept Acc ($\uparrow$,\%)} & \textbf{Label Acc ($\uparrow$,\%)} & \textbf{Runtime ($\downarrow$,s)} \\
        \midrule
        Zero-init                    & 52.31 & 58.72 & 32.74 \\
        Global prior                 & 70.19 & 65.24 & 32.11 \\
        Concept-cond.\ prior only    & 80.49 & 68.28 & 27.40 \\
        \rowcolor{blue!10}Concept-cond.\ priors (CABM)   & \textbf{89.54} & \textbf{73.01} & 32.15 \\
        \midrule
        Only edit $g$                & 89.33 & 70.12 & --- \\
        Only edit $f$                & 88.77 & 73.04 & --- \\
        \midrule
        \rowcolor{blue!10}CABM-EKFAC & \textbf{89.33} & \textbf{73.01} & 32.15 \\
        CABM-Diag                    & 89.18 & 72.56 & 29.47 \\
        CABM-FirstOrder              & 88.95 & 70.78 & \textbf{26.32} \\
        \bottomrule
        \end{tabular}%
        }
        \subcaption{\textbf{Design component ablation.}}
        \label{tab:ablation}
    \end{minipage}

    \vspace{3pt}
    \begin{minipage}[t]{0.45\linewidth}
        \vspace{0pt}
        \centering
        \includegraphics[width=\linewidth]{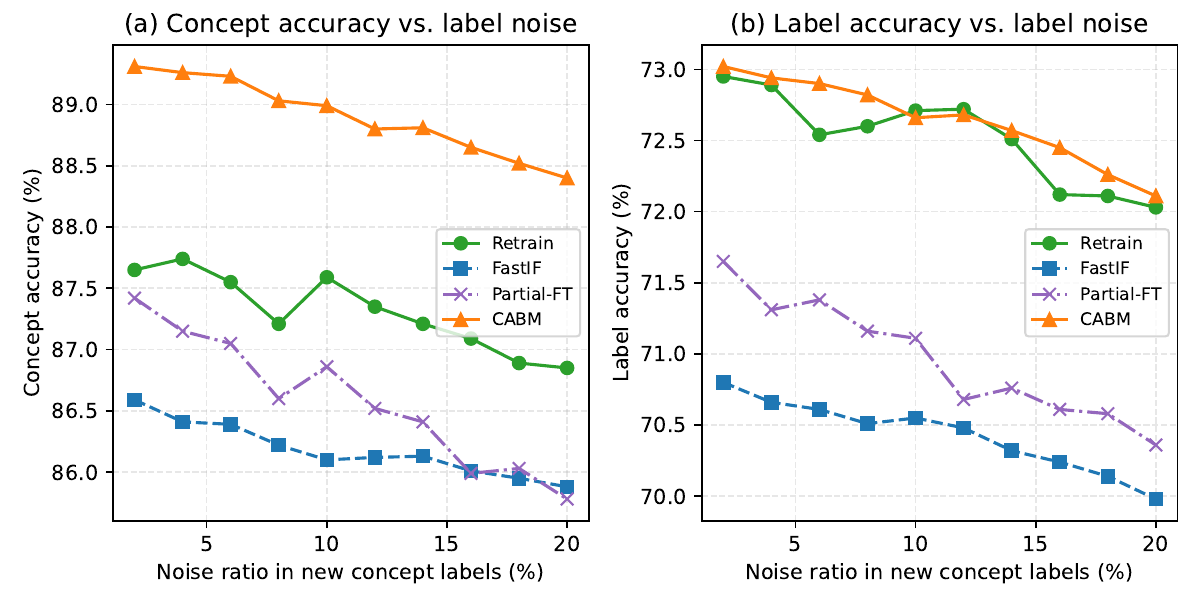}
        \subcaption{\textbf{Label noise robustness.}}
        \label{fig:ab_1}
    \end{minipage}

    \caption{\textbf{Ablation and robustness analysis.}
    (a): the first four rows use new-concept accuracy; the remaining rows use all-concept accuracy.
    (b): CABM remains stable when synthetic noise is injected into the labels of the newly added concept.}
    \label{fig:ablation_noise}
    \vspace{-8pt}
\end{figure*}

\begin{figure*}[t]
    \centering
    \includegraphics[width=0.92\linewidth]{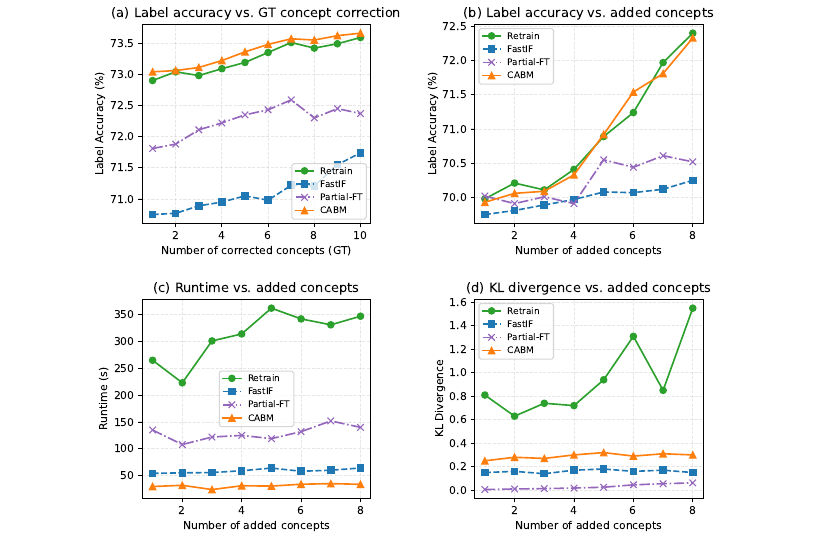}
    \caption{\textbf{Stability under concept-space expansion and expert intervention (SkinCon).}
    (a) Test-time intervention.
    (b) Sequential concept addition.
    (c) Runtime scaling.
    (d) Downstream prediction drift.}
    \label{fig:ab_2}
    \vspace{-8pt}
\end{figure*}

\paragraph{Old concepts and cumulative drift.}
Frozen old concept scores and fixed-threshold predictions are preserved.
During $32\!\to\!112$ sequential addition, original-concept accuracy stays
at $96.13\pm0.105\%$, while cumulative new-concept accuracy changes from
$94.55\%$ to $95.49\%$ across the ten batches. Maximum old-score change and
prediction-flip rate are zero in the reported runs
(Appendix~\ref{rev:sequential_preservation}). Probability-level effects can still change:
the default sequential head's prediction KL from the base reaches $0.000181$,
whereas the final full-head refit gives $0.559322$. The latter raises label
accuracy from $74.93\%$ to $79.08\%$ while changing old classification weights.
We therefore report its accuracy and drift separately from the default update.
Fig.~\ref{fig:ab_2} retains the original SkinCon stability analysis.

\paragraph{Contribution of added medical concepts.}
The average unassisted classification gain is small: $72.97\%$ to $73.01\%$
on SkinCon and $80.24\%$ to $80.55\%$ on Derm7pt. On SkinCon, correcting
the newly added concept gives $73.11\%$, compared with $73.06\%$ when
correcting a random old concept and $73.07\%$ for retraining with the new
concept corrected (Table~\ref{tab:targeted_intervention_app}). A random binary
concept receives a reported head weight of $0.002$ and gives $72.94\%$ label
accuracy (Table~\ref{tab:irrelevant_concept_app}). These controls test whether
the added pathway affects predictions, beyond its own concept accuracy.
For the default head, disabling this pathway restores base predictions.
Appendix~\ref{rev:medical_pathway} includes the matched pathway controls.

\paragraph{Initialization, correction, and robustness.}
In Fig.~\ref{fig:ablation_noise}(a), concept-conditional initialization alone
gives $80.49\%$ new-concept accuracy and $68.28\%$ label accuracy; the full
correction gives $89.54\%$ and $73.01\%$. Across 110 SkinCon concept--seed
edits, conditional initialization lowers the normalized initial gradient from
$1.916$ to $0.1702$. The gradient norm includes the bias coordinates and is
divided by the square root of the number of added parameters. The median
clipping scale rises from $0.234$ to $0.926$
(Appendix~\ref{app:rb_locality}), so more of the raw correction is retained.
These measurements connect the starting point to the size of the correction
and the severity of clipping. The first four rows evaluate new concepts,
while the other rows average all available concept outputs.
The ``Only edit $g$'' control freezes a random head extension; its construction
is specified in Appendix~\ref{app:stability_details}. Warm-start, clipping,
and local-solution diagnostics are reported separately in
Appendices~\ref{app:rb_locality}--\ref{app:rb_solution_gap}.
Fig.~\ref{fig:ablation_noise}(b) evaluates corrupted new-concept labels,
and Fig.~\ref{fig:ab_2}(a) tests intervention on concept predictions.

\subsection{Qualitative Case Studies}
\label{sec:case_study}

\begin{figure}[h]
    \centering
    \vspace{-5pt}
    \includegraphics[width=0.95\linewidth]{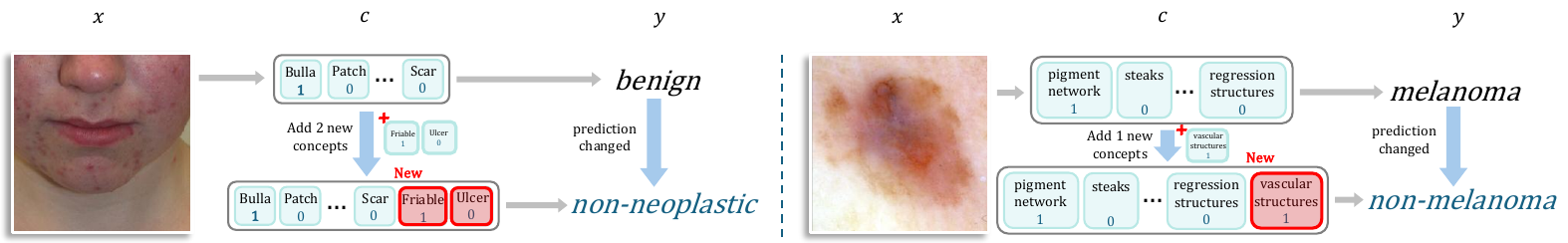}
    \caption{\textbf{Case studies on SkinCon and Derm7pt.}}
    \label{fig:case}
    \vspace{-5pt}
\end{figure}

Fig.~\ref{fig:case} illustrates two medical examples in which the added
concept pathway changes the downstream prediction while retaining the original
concept scores. These cases complement the quantitative intervention controls.

\section{Conclusion}
\label{conclusion}
CABM adds supplied concepts through explicit initialization and a single curvature-corrected update while preserving the encoder and existing concept predictors. Across five benchmarks, its predictive performance is close to retraining at lower update cost. Matched-probe and Diagonal comparisons identify the gains from the update rule, while representation and sequential-drift diagnostics make its practical scope explicit. When frozen features or one local correction are insufficient, the same diagnostics indicate whether further readout optimization or feature adaptation is useful.
\label{rev:main_end}

\FloatBarrier
\clearpage
\section*{AI use statement}
Generative AI tools were used to assist with language editing, literature discovery, and limited code development and debugging. All suggested references were verified by the authors against the original publications, and all AI-assisted code was manually reviewed and tested for correctness. Generative AI tools were not used to generate experimental data, fabricate results, or autonomously determine the scientific claims or conclusions of this work. The authors designed the methodology, conducted the experiments, analyzed the results, and verified all reported findings. We take full responsibility for the final content of this work, including any text, code, or other artifacts produced with the assistance of generative AI.

\section*{Ethics statement}
This work evaluates updates to concept-based models on existing benchmark datasets. Medical-image and facial-attribute results are research evaluations and do not establish clinical efficacy, fairness across populations, or suitability for deployment. Preserving a concept predictor can also preserve its existing errors and biases. New concepts and model updates require appropriate data permissions, expert assessment, and evaluation under the intended conditions of use.

\bibliographystyle{iclr2027_conference}
\bibliography{main}
\clearpage
\appendix

\section{Detailed Theoretical Derivations}
\label{app:derivations}

\subsection{The Appended Objective and the Influence-Function Connection}
\label{app:if_application}
The optimization variable is $\vartheta=\operatorname{vec}W_{\mathcal A}\in\mathbb R^p$, where $p=q_{\mathcal A}(h+1)$ includes every optimized bias coordinate. The objective $J_{\mathcal A}$ in Eq.~\ref{eq:appended_objective} uses a mean over samples, with a fixed convention for summing the losses of concepts added together. All gradients, curvature estimates, regularizers, and matched-reference objectives must use this same convention. The parameter norm and trust-region radius are unnormalized Euclidean quantities. The normalized gradient reported in diagnostics is $\|\nabla J_{\mathcal A}\|_2/\sqrt p$; this diagnostic normalization is not part of the update.

At an initialization $\vartheta_0$, a quadratic expansion has the form
\begin{equation}
J_{\mathcal A}(\vartheta_0+\Delta)\approx J_{\mathcal A}(\vartheta_0)+g^\top\Delta+\tfrac12\Delta^\top H_0\Delta,
\end{equation}
where $g=\nabla J_{\mathcal A}(\vartheta_0)$ and $H_0=\nabla^2J_{\mathcal A}(\vartheta_0)$. An invertible positive-definite quadratic model gives the Newton step $-H_0^{-1}g$. CABM replaces its curvature with a structured estimate and adds numerical damping. This derivation does not require $\vartheta_0$ to minimize an old objective, and does not integrate an infinitesimal influence derivative to a unit perturbation.

For comparison, influence-function differentiation requires a fixed-dimensional stationary path and an invertible old Hessian. Appending parameters that do not affect the old loss can instead create a singular old Hessian. Even when an influence derivative exists, applying it at a finite perturbation needs additional control along the solution path. These are different assumptions from the local appended-objective conditions of Theorem~\ref{thm:if_approx}.

For a row-wise sigmoid head with fixed features, binary cross-entropy is convex in the appended affine parameters. Strict positive curvature still requires conditions on the features, predictions, or explicit regularization; unregularized separable logistic regression need not have a finite minimizer. For embedding-based readouts, neither convexity nor strong convexity follows merely from freezing the encoder. Theorem~\ref{thm:if_approx} is conditional on its stated assumptions, and the reported solution-gap diagnostic concerns the row-wise SkinCon block.

\subsection{EK-FAC Construction, Dimensions, and Approximation Scope}
\label{app:ekfac_deriv}
Let $d=h+1$, $q=q_{\mathcal A}$, and use column-major vectorization. Each sample's data-loss gradient has the outer-product form $s_i\bar\phi_i^\top\in\mathbb R^{q\times d}$. Thus
\begin{equation}
v_i=\bar\phi_i\otimes s_i,\qquad
F=\frac1n\sum_i(\bar\phi_i\bar\phi_i^\top)\otimes(s_is_i^\top).
\end{equation}
The K-FAC approximation replaces this joint second moment by the product of its two empirical second moments, $D\otimes B$. It is an approximation to the empirical Fisher, not an equality with the Hessian. In particular, using observed-label gradient outer products is different from taking an expectation over labels sampled from the predictive distribution. The observed empirical Fisher and the loss Hessian can differ even before factorization.

With $Q=Q_D\otimes Q_B$, EK-FAC replaces the diagonal of the curvature in this orthonormal basis by
\begin{equation}
\operatorname{diag}(Q^\top FQ)=\operatorname{vec}\Lambda^*,\qquad
\Lambda^*=\frac1n\sum_i(Q_B^\top s_i\bar\phi_i^\top Q_D)\odot(Q_B^\top s_i\bar\phi_i^\top Q_D).
\end{equation}
Off-diagonal entries in this basis are discarded. This eigenvalue correction distinguishes EK-FAC~\citep{george2018fast} from using only the inverse factors $B^{-1}GD^{-1}$ of K-FAC~\citep{martens2015optimizing}. For an isotropic objective penalty, $G$ includes its gradient $\rho W$, while its Hessian contributes $\rho I$ separately from damping $\lambda I$. For a non-isotropic penalty (for example, one excluding bias coordinates), use its actual Hessian in the solve; adding a single $\rho$ to all eigenvalues is not generally equivalent.

The dense matrix is $p\times p$ with $p=qd$. Storing the two eigensystems and corrected spectrum requires $O(d^2+q^2+qd)$ values rather than $O(q^2d^2)$. Forming factors costs $O(n(d^2+q^2))$ and their eigendecompositions cost $O(d^3+q^3)$. Forming the corrected spectrum also requires transforming per-sample features and output gradients and accumulating $qd$ entries; these operations are not eliminated by the factorization. Cached feature-side quantities may be reused when the encoder and sample set are unchanged. For $q=1$, dense feature-side storage remains $O(d^2)$, so single-concept experiments do not establish an asymptotic storage advantage.

The reported CelebA configuration uses $t=2$, $h=512$, embedding size $m=32$, and actual appended width $q_{\mathcal A}=128$, hence $p=65{,}664$. The binary-row formula $p=t(h+1)$ applies only when $q_{\mathcal A}=t$.

Approximation can be poor when feature/output-gradient dependence is strong, off-diagonal curvature in the Kronecker eigenbasis is substantial, or the empirical Fisher poorly represents the Hessian. Ill-conditioned factors and large or redundant appended blocks can also make the update sensitive. A concept absent from the fixed representation cannot generally be recovered by a head-only edit. Neither damping nor clipping removes these limitations.

\subsection{Label Predictor Adaptation}
\label{app:label_deriv}
For ridge regression, the normal equations for the expanded design are
\begin{equation}
\begin{bmatrix}A&U\\U^\top&T\end{bmatrix}
\begin{bmatrix}V_C\\V_A\end{bmatrix}
=\begin{bmatrix}C^\top Y/n\\Z^\top Y/n\end{bmatrix},
\qquad S=T-U^\top A^{-1}U.
\end{equation}
With $\rho>0$, the full Gram matrix, $A$, and $S$ are positive definite. Eliminating $V_C$ gives Eq.~\ref{eq:ridge_schur}. Equivalently,
\begin{equation}
\begin{bmatrix}A&U\\U^\top&T\end{bmatrix}^{-1}
=\begin{bmatrix}
A^{-1}+A^{-1}US^{-1}U^\top A^{-1}&-A^{-1}US^{-1}\\
-S^{-1}U^\top A^{-1}&S^{-1}
\end{bmatrix}.
\end{equation}
Here $A$ is $d_C\times d_C$, whereas $Z^\top Z$ is $d_A\times d_A$; these matrices cannot be added to describe column augmentation. In practice, cached factorizations and linear solves can replace explicit inverses. The complexity in the main text excludes construction of $C^\top Z$ and $Z^\top Z$, which costs $O(nd_Cd_A+nd_A^2)$, and the output-dependent right-hand-side calculations. The ridge solution reoptimizes both old and new coefficients. It is exact for this fixed-design ridge objective, not for a model whose representation is retrained.

The default linear-softmax variant instead fixes $V_C,b$ and optimizes the newly appended $V_A$, initialized at zero. Its per-sample gradient is an outer product of the new input $z_i$ and the softmax residual, so its own empirical-Fisher EK-FAC factors can be constructed by the same procedure. Apply numerical damping and radial clipping to this block separately. A single such update need not equal a converged logistic regression solution.

\section{Theoretical Proofs}
\label{app:proofs}

\subsection{Proof of Theorem~\ref{thm:if_approx}}
\label{app:theory_consistency}
Let $e=\vartheta_0-\vartheta^*$. Strong convexity and stationarity give
\begin{equation}
\mu\|e\|_2^2\le\langle\nabla J_{\mathcal A}(\vartheta_0)-\nabla J_{\mathcal A}(\vartheta^*),e\rangle
=\langle g,e\rangle\le\|g\|_2\|e\|_2,
\end{equation}
so $\|e\|_2\le\|g\|_2/\mu$. The exact Newton step at $\vartheta_0$ satisfies
\begin{align}
\vartheta_0-H_0^{-1}g-\vartheta^*
&=H_0^{-1}\int_0^1[H_0-\nabla^2J_{\mathcal A}(\vartheta^*+se)]e\,ds,\\
\|\vartheta_0-H_0^{-1}g-\vartheta^*\|_2
&\le\frac{M}{2\mu}\|e\|_2^2
\le\frac{M}{2\mu^3}\|g\|_2^2.
\end{align}
The line segment is contained in the assumed convex neighborhood. Replacing $H_0^{-1}$ by $P$ adds at most $\delta\|g\|_2$. Replacing the raw step by the clipped step adds at most $\|\Delta-\Delta^{\rm raw}\|_2$. The triangle inequality yields Eq.~\ref{eq:local_bound}. No assumption that the clipped iterate is stationary is used.

\paragraph{What the inverse-curvature error includes.}
Let $K=\widetilde F+\nabla^2R_{\mathcal A}(\vartheta_0)+\lambda I$ be positive definite with $K\succeq\nu I$, so $P=K^{-1}$. The inverse identity gives
\begin{equation}
\|P-H_0^{-1}\|_2
\le\frac{\|H_0-K\|_2}{\mu\nu}
\le\frac{\|H_{\rm data}-F\|_2+\|F-\widetilde F\|_2+\lambda}{\mu\nu},
\end{equation}
where $H_{\rm data}$ is the exact data-loss Hessian at the initialization. If the explicit-regularizer Hessian is itself approximated, its approximation error must also be included. Consequently, a dense empirical-Fisher comparator isolates neither the complete Hessian approximation error nor the damping error. A measured solution gap evaluates the actual approximation against a matched solution but does not verify every assumption or constant of the theorem.

\paragraph{Warm-start conditions.}
The bound is informative when the same-objective stationary reference is in a neighborhood with controlled curvature and $\|g\|_2$ is small relative to $\mu$ and $M$. Concept-conditional initialization is a heuristic for reaching such a regime; it is not a proof that this happens. Under Gaussian class-conditional features with common isotropic covariance, a discriminant slope is proportional to the centroid difference, but its intercept also contains a difference of squared centroid norms. The prevalence-only intercept in Eq.~\ref{eq:concept_init} omits this term. We therefore do not identify this initializer with an exact Bayes or logistic optimum.

\subsection{Proof of Proposition~\ref{thm:stability}}
\label{app:stability_consistency}
Taylor's theorem with an $M$-Lipschitz Hessian gives
\begin{equation}
J_{\mathcal A}(\vartheta_0+\Delta)-J_{\mathcal A}(\vartheta_0)
=g^\top\Delta+\tfrac12\Delta^\top H_0\Delta+R_3,
\qquad |R_3|\le\tfrac M6\|\Delta\|_2^3.
\end{equation}
Subtracting the quadratic model using $\widetilde H$ and applying the spectral-norm bound yields Eq.~\ref{eq:model_error}. This controls model error; it does not assert that every feasible step decreases the objective.

For the intervention claim, write $\ell_b=V_C^\top c^{(j\leftarrow b)}+b_0$ for the unchanged old logits under intervention $b\in\{0,1\}$, and set $a=V_A^\top z$. Then
\begin{equation}
I_j(V_A)=\operatorname{softmax}(\ell_1+a)-\operatorname{softmax}(\ell_0+a).
\end{equation}
The softmax Jacobian is $\operatorname{diag}(p)-pp^\top$ and has spectral norm at most $1/2$: its maximum absolute row sum is $2p_i(1-p_i)\le1/2$, and it is symmetric. Thus each probability vector changes by at most $\|a\|_2/2$. The triangle inequality and $\|V_A^\top z\|_2\le\|V_A\|_F\|z\|_2$ prove
\begin{equation}
\|I_j(V_A)-I_j(0)\|_2\le\|a\|_2\le\|z\|_2r_f.
\end{equation}
This holds with new concept predictions fixed during the old-concept intervention. It does not apply unchanged to a nonlinear head, an intervention that also changes $z$, or the ridge variant that refits $V_C$. The empirical normalized aggregate intervention metric is a related diagnostic, not numerically the same quantity as this per-input absolute bound.

Finally, old concept-output invariance requires no curvature argument: evaluating the same fixed encoder, old parameters, and old readout gives the same old output. This structural fact alone says nothing about preservation of downstream probabilities. Radial clipping enforces $\|\Delta\|_2\le r$ explicitly. A fixed damped solve can violate this radius, and radial rescaling is generally not the exact minimizer of a non-isotropic quadratic under a Euclidean radius constraint.

\clearpage
\section{Algorithm and Pseudocode}
\label{algorithm}
\begin{algorithm}[H]
\caption{CABM with blockwise EK-FAC and explicit radius enforcement}
\label{alg:cabm}
\begin{algorithmic}[1]
\REQUIRE Trained model; training inputs, labels, and new concept labels; concept-block initialization; explicit objective regularizers; numerical damping $\lambda$; radii $r_g,r_f$.
\ENSURE Expanded concept predictor and adapted label head.
\STATE Freeze the encoder and old concept pathway; cache features $\bar\phi_i$ and old head inputs $C$.
\STATE Initialize $W_{\mathcal A}^{(0)}$; use Eq.~\ref{eq:concept_init} for binary concept rows.
\STATE Compute $G_{\mathcal A}=\nabla J_{\mathcal A}(W_{\mathcal A}^{(0)})$ with the specified objective regularizer.
\STATE Compute sample output gradients $s_i$, factors $D,B$, and eigenvectors $Q_D,Q_B$.
\STATE Compute corrected diagonal $\Lambda^*$ using Eq.~\ref{eq:ekfac_eigenvalues}.
\STATE Solve for the damped raw step; Eq.~\ref{eq:ekfac_update} applies to isotropic regularization.
\STATE Clip the raw concept step using Eq.~\ref{eq:radial_clip}; update only $W_{\mathcal A}$.
\STATE Compute the appended label-head inputs $Z$ from the updated concept block.
\IF{ridge-head variant}
  \STATE Form $U,T,S$; compute $V_A,V_C$ by Eq.~\ref{eq:ridge_schur} with the ridge penalty $\rho$.
\ELSE
  \STATE Keep old softmax coefficients and bias fixed; initialize new coefficients $V_A=0$.
  \STATE Compute the label-loss gradient and label-block EK-FAC factors on $Z$.
  \STATE Compute a damped raw step and radially clip it to Frobenius radius $r_f$.
  \STATE Set $V_A$ to the clipped label-head update.
\ENDIF
\STATE \textbf{Return} the expanded model.
\end{algorithmic}
\end{algorithm}

\FloatBarrier

\section{Additional Evaluation and Diagnostics}
\label{app:rb_diagnostics}

\subsection{Concept Accuracy and Preservation}
\label{app:rb_calibration}

For SkinCon, Derm7pt, CUB, and AwA2, \emph{All Concept Acc.} is the macro-average of binary prediction accuracy over the concept outputs available in the evaluated model. This is an average over $k$ outputs for the base model and $k+t$ outputs after expansion. We distinguish this metric from accuracy on the appended concepts alone. We also distinguish old-concept accuracy evaluated with the original thresholds from old-concept accuracy after validation-set threshold recalibration. In Table~\ref{tab:rb_calibration}, the expanded-set accuracy is $A_{\mathrm{all}}=(kA_{\mathrm{old,recal}}+tA_{\mathrm{new}})/(k+t)$, with $(k,t)=(21,1)$ for SkinCon and $(6,1)$ for Derm7pt.

The encoder and all pre-existing concept-prediction parameters are frozen. Consequently, with evaluation mode, the same input features, and the original thresholds, old concept scores and binary predictions are unchanged up to floating-point precision. Changes in recalibrated accuracy are evaluation effects rather than changes to the old predictor.
\begin{table}[htbp]
\centering
\caption{Separating old, new, and all-concept accuracy (\%). The fixed-threshold columns directly test old prediction preservation.}
\label{tab:rb_calibration}
\small
\setlength{\tabcolsep}{4pt}
\begin{tabular}{llrrrr}
\toprule
Dataset & Model & Old fixed & Old recalibrated & New & All \\
\midrule
SkinCon & Base & 88.77 & 88.77 & -- & 88.77 \\
& CABM & 88.77 & 89.32 & 89.54 & 89.33 \\
Derm7pt & Base & 74.45 & 74.45 & -- & 74.45 \\
& CABM & 74.45 & 74.89 & 75.37 & 74.96 \\
\bottomrule
\end{tabular}
\end{table}

Exact score preservation does not imply unchanged downstream effects. We therefore evaluate the normalized $L_1$ change in the probability-level intervention effects of old concepts after label-head expansion, denoted $D_{\mathrm{int}}$. Table~\ref{tab:rb_intervention} reports this behavior together with new-concept and label accuracy. CABM's drift is lower than retraining in both medical datasets; the old predictor's structural invariance and the label head's empirical intervention stability are separate properties.
\begin{table}[htbp]
\centering
\caption{Old-concept intervention stability and learning of appended concepts. Accuracy is in percent; smaller $D_{\mathrm{int}}$ means less change in intervention effects. Old accuracy uses recalibrated thresholds.}
\label{tab:rb_intervention}
\small
\setlength{\tabcolsep}{5pt}
\begin{tabular}{llrrrr}
\toprule
Dataset & Method & Old acc. & New acc. & $D_{\mathrm{int}}$ & Label acc. \\
\midrule
SkinCon & Retraining & 87.85 & 86.53 & 0.068 & 72.99 \\
& Partial-FT & 89.20 & 40.14 & 0.011 & 71.79 \\
& CABM & 89.32 & 89.54 & 0.006 & 73.01 \\
\midrule
Derm7pt & Retraining & 74.76 & 74.35 & 0.091 & 80.23 \\
& Partial-FT & 74.86 & 61.49 & 0.014 & 78.49 \\
& CABM & 74.89 & 75.37 & 0.009 & 80.55 \\
\bottomrule
\end{tabular}
\end{table}

\subsection{CelebA: Incomplete Bottleneck and Decoded Attributes}
\label{app:rb_celeba}

Eight approximately balanced binary attributes define an eight-bit vector and a 256-way downstream class. The base model uses four annotated attributes $a_{1:4}$, two more annotated attributes $a_{5:6}$ are added together, and two task-relevant attributes $a_{7:8}$ remain unannotated. The uniform chance accuracy is $1/256\approx0.39\%$. Both CABM and retraining receive the same six annotated attributes after expansion.

Concept accuracy is the macro-average of binary accuracy at the explicitly modeled concept outputs. The base model obtains $51.08\%$ over four concepts; its old concept predictions remain unchanged under CABM. The two appended concepts obtain $68.15\%$, giving $(4\times51.08+2\times68.15)/6=56.77\%$ over the expanded six-concept set. These concept-head measurements differ from decoding the predicted downstream class into its eight constituent bits.

Table~\ref{tab:rb_celeba_decoded} reports exact-match accuracy for the two added bits and the two unannotated bits decoded from the predicted 256-way class. The uniform chance level for either two-bit group is $25\%$. The two added bits are recovered substantially more accurately than the still-unannotated bits.
\begin{table}[htbp]
\centering
\caption{CelebA label and decoded-attribute results (\%). Label standard deviations are across three concept-selection settings. CABM is deterministic conditional on the base checkpoint and setting.}
\label{tab:rb_celeba_decoded}
\small
\setlength{\tabcolsep}{5pt}
\begin{tabular}{lrrr}
\toprule
Method & 256-way label acc. & Added bits exact match & Unannotated bits exact match \\
\midrule
Base & $41.91\pm0.35$ & 48.81 & 47.60 \\
Retraining & $42.78\pm0.61$ & 95.54 & 48.81 \\
Partial-FT & $42.66\pm0.47$ & 95.16 & 47.27 \\
CABM & $43.66\pm0.32$ & 96.03 & 48.92 \\
\bottomrule
\end{tabular}
\end{table}

\subsection{Warm Start and Trust-Region Behavior}
\label{app:rb_locality}

For each binary concept $a$, concept-conditional initialization uses training-feature means conditioned on the presence or absence of that concept:
\begin{align}
\mu_{a,1}&=\mathbb{E}[\phi(x)\mid\widetilde c_a=1], &
\mu_{a,0}&=\mathbb{E}[\phi(x)\mid\widetilde c_a=0],\nonumber\\
w_a^{(0)}&=\alpha(\mu_{a,1}-\mu_{a,0}), &
b_a^{(0)}&=\log\frac{\pi_a}{1-\pi_a},\qquad
\pi_a=\Pr(\widetilde c_a=1).
\end{align}
This is an isotropic-covariance LDA-inspired centroid-difference heuristic, with a prevalence-based intercept, rather than an optimal solution. The conditioning groups are defined by the concept annotation, not the downstream class.

For the SkinCon analysis, the editable block contains one concept row and its bias, so $p_A=2049$. We normalize its gradient norm by $\sqrt{p_A}$. With radius $r=0.1$, the raw step is projected radially:
\begin{equation}
\Delta\vartheta_A^{\mathrm{clip}}=
\alpha_{\mathrm{clip}}\Delta\vartheta_A^{\mathrm{raw}},\qquad
\alpha_{\mathrm{clip}}=
\min\left\{1,\frac{r}{\|\Delta\vartheta_A^{\mathrm{raw}}\|_2}\right\},
\end{equation}
where $\alpha_{\mathrm{clip}}=1$ for a zero raw step. Tables~\ref{tab:rb_initialization} and~\ref{tab:rb_clipping} aggregate 110 concept--seed edits. The prior-only ablation reports $68.28\%$ label accuracy, compared with $73.01\%$ for full CABM. Concept-conditional initialization reduces both the gradient magnitude and the severity of projection. Its post-update gradient need not vanish because the curvature is approximate and the step can be clipped.
\begin{table}[htbp]
\centering
\caption{SkinCon warm-start ablation. Gradient norms include the appended bias coordinates and are divided by $\sqrt{p_A}$. Runtime uses synchronized measurements with the same deterministic batched solver.}
\label{tab:rb_initialization}
\small
\setlength{\tabcolsep}{4pt}
\begin{tabular}{lrrrr}
\toprule
Initialization and update & Pre-gradient & Post-gradient & Label acc. (\%) & Time (s) \\
\midrule
Zero + EK-FAC & 1.916 & 0.5081 & 58.72 & 32.74 \\
Global prior + EK-FAC & 0.2613 & 0.1130 & 65.24 & 32.11 \\
Concept-conditional only & 0.1702 & -- & 68.28 & 27.40 \\
Concept-conditional + EK-FAC & 0.1702 & 0.08914 & 73.01 & 32.15 \\
\bottomrule
\end{tabular}
\end{table}

\begin{table}[htbp]
\centering
\caption{Trust-region activation and severity on SkinCon. The raw norm and radial scale are medians; the normalized clipping residual is a mean. Clipping frequency alone does not describe its severity.}
\label{tab:rb_clipping}
\small
\setlength{\tabcolsep}{4pt}
\begin{tabular}{lrrrrr}
\toprule
Initialization & Clipped / total & Clipped (\%) & Raw norm & $\alpha_{\mathrm{clip}}$ & Residual \\
\midrule
Zero & 110 / 110 & 100.0 & 0.428 & 0.234 & 0.0076 \\
Global prior & 92 / 110 & 83.6 & 0.184 & 0.543 & 0.0022 \\
Concept-conditional & 61 / 110 & 55.5 & 0.108 & 0.926 & 0.0005 \\
\bottomrule
\end{tabular}
\end{table}

\subsection{Curvature Approximation and Update Dimensions}
\label{app:rb_curvature}

The number of added concepts $t$ need not equal the output width $q_A$ of the optimized block. With feature dimension $h$ and a bias coordinate, dense curvature has dimension $p=q_A(h+1)$. In the CelebA embedding configuration, $m=32$ and $q_A=128$ for two appended concepts. In the row-wise configurations, $q_A=t$. Table~\ref{tab:rb_dimensions} lists representative dimensions. For single-concept SkinCon and Derm7pt edits, the feature-side factor is as large as the dense block, so these settings do not provide an asymptotic factor-storage advantage.
\begin{table}[htbp]
\centering
\caption{Appended-block dimensions and FP32 curvature storage. The last column counts the two factor matrices, not peak memory. EK-FAC additionally stores $q_A(h+1)$ corrected eigenvalues; feature caches, eigensystems, and solver workspaces are excluded. Units are decimal MB and GB.}
\label{tab:rb_dimensions}
\small
\setlength{\tabcolsep}{4pt}
\begin{tabular}{lrrrrrr}
\toprule
Setting & $t$ & $h$ & $q_A$ & $p$ & Dense & Factors \\
\midrule
SkinCon & 1 & 2048 & 1 & 2049 & 16.79 MB & 16.79 MB \\
Derm7pt & 1 & 2048 & 1 & 2049 & 16.79 MB & 16.79 MB \\
CelebA & 2 & 512 & 128 & 65664 & 17.25 GB & 1.12 MB \\
AwA2, +5 & 5 & 512 & 5 & 2565 & 26.32 MB & 1.05 MB \\
AwA2, +15 & 15 & 512 & 15 & 7695 & 236.85 MB & 1.05 MB \\
CUB, +15 & 15 & 2048 & 15 & 30735 & 3.78 GB & 16.79 MB \\
\bottomrule
\end{tabular}
\end{table}

On AwA2 with five added concepts, we construct the unfactorized empirical Fisher
\begin{equation}
F_{\mathrm{dense}}=\frac1n\sum_{i=1}^n v_i v_i^\top,
\qquad v_i=\operatorname{vec}(s_i\bar\phi_i^\top).
\end{equation}
We compare its damped update with EK-FAC and Diagonal using the same cached features, initialization, gradient, damping $\lambda=10^{-3}$, trust-region radius $r=0.1$, and label-head adaptation. Dense construction is feasible at this scale. The comparison isolates the effect of factorization relative to the empirical Fisher; it does not measure the empirical-Fisher-to-Hessian discrepancy in a Hessian-based approximation guarantee.
\begin{table}[htbp]
\centering
\caption{AwA2 +5 curvature comparison. Direction error and cosine are measured against the dense empirical-Fisher update. Accuracy is in percent; times are in seconds. Curvature storage excludes caches and workspaces, and the EK-FAC factor count excludes its corrected diagonal.}
\label{tab:rb_dense_curvature}
\resizebox{\linewidth}{!}{%
\begin{tabular}{lrrrrrrr}
\toprule
Method & Relative error & Cosine & Concept acc. & Label acc. & Curvature + solve & Total edit & Storage \\
\midrule
Dense empirical Fisher & 0.000 & 1.000 & 97.54 & 90.16 & 4.80 & 336.2 & 26.32 MB \\
EK-FAC & 0.17 & 0.984 & 97.52 & 90.15 & 0.24 & 331.6 & 1.05 MB \\
Diagonal & 0.39 & 0.921 & 97.46 & 90.10 & 0.07 & 331.4 & 0.010 MB \\
\bottomrule
\end{tabular}}
\end{table}

The end-to-end accuracy advantage over Diagonal is modest. Table~\ref{tab:rb_diagonal} shows that Diagonal is a competitive alternative, while EK-FAC attains slightly higher accuracy at a small additional runtime.
\begin{table}[htbp]
\centering
\caption{Curvature trade-offs in single- and multi-concept edits. Concept accuracy is averaged over the expanded concept set.}
\label{tab:rb_diagonal}
\small
\setlength{\tabcolsep}{5pt}
\begin{tabular}{llrrr}
\toprule
Setting & Method & Concept acc. (\%) & Label acc. (\%) & Time (s) \\
\midrule
SkinCon, +1 & EK-FAC & 89.33 & 73.01 & 32.15 \\
& Diagonal & 89.18 & 72.56 & 29.47 \\
& First-order & 88.95 & 70.78 & 26.32 \\
\midrule
AwA2, +15 & EK-FAC & 97.58 & 90.16 & 452.00 \\
& Diagonal & 97.34 & 89.93 & 449.31 \\
\bottomrule
\end{tabular}
\end{table}

\subsection{Matched-Scope Solution Diagnostics}
\label{app:rb_solution_gap}

For a parameter-space comparison, the converged reference must use the same feature basis and editable parameters. We therefore compare the SkinCon appended concept block, including its bias, with Converged Probe-LR on the same objective $J_A$. Explicit objective regularization is shared by both methods and is distinct from numerical damping. Unrestricted full retraining changes the encoder and additional parameters, so it remains a predictive-performance comparator rather than a parameter-distance reference for this diagnostic.

Table~\ref{tab:rb_solution_gap} reports normalized distances to the converged reference for the raw and clipped solutions ($E_{\mathrm{raw}}$ and $E_{\mathrm{final}}$), the mean normalized clipping residual $\overline E_{\mathrm{clip}}$, and the relative objective gap $E_{\mathrm{obj}}$. Across the 110 SkinCon concept--seed runs, final solution distance has Pearson correlations $0.74$ and $0.81$ with the pre-update normalized gradient and its square, respectively. These are empirical associations, not a measurement of all constants or error terms in the local bound.
\begin{table}[htbp]
\centering
\caption{SkinCon solution diagnostics for the appended concept-predictor block. The reference row has zero gap values by definition; its residual normalized gradient is nonzero because convergence is numerical.}
\label{tab:rb_solution_gap}
\small
\setlength{\tabcolsep}{5pt}
\begin{tabular}{lrrrrr}
\toprule
Method & $E_{\mathrm{raw}}$ & $E_{\mathrm{final}}$ & $\overline E_{\mathrm{clip}}$ & $E_{\mathrm{obj}}$ & Post-gradient \\
\midrule
Converged Probe-LR & 0.0000 & 0.0000 & 0.0000 & 0.0000 & 0.0008 \\
CABM--EK-FAC & 0.0214 & 0.0217 & 0.0005 & 0.0029 & 0.08914 \\
Diagonal & 0.0481 & 0.0486 & 0.0008 & 0.0081 & 0.1287 \\
\bottomrule
\end{tabular}
\end{table}

\subsection{Correlated and Redundant Concepts}
\label{app:rb_redundancy}

For each appended concept $a$, we compute its maximum absolute correlation with an existing annotation,
\begin{equation}
\rho_a=\max_{j\le k}\left|\operatorname{corr}(\widetilde c_a,c_j)\right|.
\end{equation}
The 22 SkinCon leave-one-out additions are divided into low-, medium-, and high-correlation tertiles containing 8, 7, and 7 additions. We also evaluate one random concept and one exact duplicate. Correlation cannot alter the frozen old concept scores, but it can affect fitting of the appended block and identifiability of downstream attribution.
\begin{table}[htbp]
\centering
\caption{SkinCon correlation and redundancy diagnostics. Accuracy is in percent. The last column is the reported weight assigned to the appended concept in the label head.}
\label{tab:rb_redundancy}
\small
\setlength{\tabcolsep}{4pt}
\begin{tabular}{lrrrrrr}
\toprule
Added concept & Count & Mean $\rho_a$ & $D_{\mathrm{int}}$ & New acc. & Label acc. & Weight \\
\midrule
Random & 1 & 0.04 & 0.001 & 50.10 & 72.94 & 0.002 \\
Low correlation & 8 & 0.18 & 0.004 & 90.42 & 73.05 & 0.031 \\
Medium correlation & 7 & 0.43 & 0.006 & 89.63 & 73.02 & 0.026 \\
High correlation & 7 & 0.71 & 0.011 & 88.54 & 72.98 & 0.019 \\
Exact duplicate & 1 & 1.00 & 0.014 & 89.32 & 72.97 & 0.008 \\
\bottomrule
\end{tabular}
\end{table}

Across the correlation tertiles, new-concept accuracy decreases from $90.42\%$ to $88.54\%$ and intervention drift rises from $0.004$ to $0.011$, while label accuracy varies by $0.07$ percentage points. The exact duplicate returns to the base label accuracy of $72.97\%$. Perfect redundancy can preserve predictions while making separate concept-to-label attribution non-identifiable without additional constraints or supervision.

\subsection{Timing and Repeated-Edit Limitations}
\label{app:rb_timing_failures}

The converged frozen-feature baseline includes both appended-block optimization and label-head adaptation. It uses the same cached feature representation and downstream update as CABM. Table~\ref{tab:rb_speedups} separates speedups against this matched baseline, Partial-FT, and full retraining. The comparison with full retraining includes the additional cost of optimizing the encoder and is therefore distinct from the frozen-feature comparisons.
\begin{table}[htbp]
\centering
\caption{CABM runtime and speedup by comparator. Ratios are computed from the reported mean times and rounded to one decimal place.}
\label{tab:rb_speedups}
\small
\setlength{\tabcolsep}{7pt}
\begin{tabular}{lrrrr}
\toprule
Dataset & CABM (s) & vs. Retraining & vs. Partial-FT & vs. Probe-LR \\
\midrule
SkinCon & 32.15 & $10.8\times$ & $3.9\times$ & $1.5\times$ \\
Derm7pt & 27.7 & $12.4\times$ & $4.1\times$ & $1.4\times$ \\
CUB & 194.0 & $61.5\times$ & $3.7\times$ & $1.5\times$ \\
CelebA & 46.8 & $31.0\times$ & $19.1\times$ & $1.5\times$ \\
AwA2 & 395.3 & $18.2\times$ & $10.6\times$ & $1.2\times$ \\
\bottomrule
\end{tabular}
\end{table}

Repeated additions do not accumulate score-level changes in previously introduced concepts, since their predictor parameters are frozen at each later edit. This does not guarantee bounded cumulative downstream drift or uniformly accurate local approximations. An incomplete frozen representation, near-duplicate concepts, a large pre-update gradient, ill-conditioned curvature, repeated severe clipping, or very large appended blocks can all make one-step expansion unreliable.

Useful diagnostics include old--new concept correlation, normalized gradient magnitude, curvature conditioning, raw step norm, clipping scale, downstream prediction drift, and old-concept intervention-effect drift. If the local approximation is inadequate, iterative block optimization, representation adapters, or full retraining are appropriate alternatives.
\FloatBarrier

\section{Dataset and Experiment Details}
\label{supply:dataset}

\begin{table}[h]
\centering
\caption{Summary of datasets and concept addition protocols.}
\label{tab:dataset_protocol_summary_app}
\resizebox{\linewidth}{!}{%
\scriptsize
\setlength{\tabcolsep}{4pt}
\begin{tabular}{l|c|c|c|l}
\toprule
\textbf{Dataset} & \textbf{Domain} & \textbf{Images} & \textbf{Concept Setting} & \textbf{Addition Protocol} \\
\midrule
SkinCon & Dermatology & 2,250 concept-labeled & 22 clinical concepts & Leave-one-out single concept addition \\
Derm7pt & Dermoscopy & 1,011 & 7 dermoscopic concepts & Leave-one-out single concept addition \\
CUB & Birds & 11,788 & 112 visual attributes & Batch semantic group addition \\
CelebA & Faces & $>$200K & 8 defining attributes / 256 labels & Add 2 held-out concepts simultaneously \\
AwA2 & Animals & 37,322 & 85 attributes & Add back 5/10/15 removed concepts \\
\bottomrule
\end{tabular}%
}

\end{table}

\subsection{Datasets}
\label{app:datasets}

\paragraph{SkinCon.}
SkinCon~\citep{daneshjou2022skincon} is a dermatology benchmark containing high-resolution clinical images annotated with fine-grained dermatologic concepts and lesion diagnoses.
Although the full dataset is larger, only a subset of \textbf{2,250 images} includes expert-verified dense concept annotations.
These concept-labeled samples contain binary clinical concepts describing morphological and chromatic attributes, together with a 3-way disease label: \emph{non-neoplastic}, \emph{benign}, and \emph{malignant}.
We use a curated subset of \textbf{22 concepts} chosen for sufficient frequency:
\begin{quote}
\footnotesize
Papule, Plaque, Pustule, Bulla, Patch, Nodule, Ulcer, Crust,
Erosion, Atrophy, Exudate, Telangiectasia, Scale, Scar, Friable,
Dome-shaped, Brown, White, Purple, Yellow, Black, and Erythema.
\end{quote}

\paragraph{Derm7pt.}
Derm7pt~\citep{kawahara2018seven} is a dermoscopic benchmark based on the classical 7-point checklist used in melanoma diagnosis.
It contains \textbf{1,011} dermoscopic images annotated with seven clinically meaningful dermoscopic criteria:
\begin{quote}
\footnotesize
pigment network,
streaks,
pigmentation,
regression structures,
dots and globules,
blue whitish veil,
and vascular structures.
\end{quote}
The downstream task is binary disease classification: \emph{melanoma} vs.\ \emph{non-melanoma}.

\paragraph{CUB-200-2011.}
CUB~\citep{wah2011caltech} contains \textbf{11,788 images} across \textbf{200 bird species}.
Following standard CBM preprocessing~\citep{koh2020concept}, we denoise instance-level attributes by aggregating them into class-level majority votes and retain \textbf{112 concepts}.
For batch concept addition, we isolate semantic concept groups such as \textit{Wing Color}, \textit{Bill Shape}, \textit{Tail Pattern}, \textit{Upperparts Color}, and \textit{Underparts Color}.

\paragraph{CelebA.}
CelebA~\citep{liu2015deep} is a large-scale facial attribute dataset with over 200K images.
Following the concept embedding model protocol~\citep{espinosa2022concept}, eight binary attributes encode a 256-way downstream class. Six attributes are available as explicit concept annotations; two further task-relevant attributes remain unannotated.
The base CBM is trained on 4 randomly selected concepts, and the remaining 2 concepts are inserted simultaneously.

\paragraph{AwA2.}
Animals with Attributes 2 (AwA2)~\citep{xian2018zero} contains \textbf{37,322 images}, \textbf{50 animal classes}, and \textbf{85 semantic attributes}.
Following the protocol used by energy-based CBMs~\citep{ECBM}, we remove 5, 10, and 15 concepts from the base model and evaluate adding them back.

\subsection{Concept Addition Protocols and Metrics}
\label{app:protocol_metrics}

\paragraph{Concept addition protocols.}
For \textbf{single-concept addition} on SkinCon and Derm7pt, we use a leave-one-out protocol.
A base CBM is trained with one concept removed, and the held-out concept is later inserted post hoc.
This yields 22 addition settings for SkinCon and 7 addition settings for Derm7pt.

For \textbf{batch concept addition} on CUB, we exclude the selected semantic group's prediction units and concept-label losses before training the base CBM. We then add the group in one post-hoc update.
The main group-wise evaluation uses \textit{Wing Color}, \textit{Bill Shape}, and \textit{Tail Pattern}; the sequential addition experiment further evaluates \textit{Upperparts Color} and \textit{Underparts Color}.

For \textbf{large-scale concept addition} on AwA2, we remove 5, 10, or 15 concepts from the base model and evaluate adding them back.
For \textbf{CelebA}, the base model is trained with 4 concepts, and the remaining 2 concepts are inserted simultaneously.

\paragraph{Metrics.}
We report downstream classification accuracy (\textbf{Label Acc.}), concept prediction accuracy (\textbf{Concept Acc.}), and wall-clock update time in seconds (\textbf{Runtime}).
Runtime includes feature/statistics caching, curvature estimation, and parameter update for CABM, and full optimization time for gradient-based baselines.
All methods start from the same trained base CBM and are evaluated on the same test split.
For the main table, we report averages over all concept-addition settings within each dataset.
Detailed per-concept and per-group results are reported in Appendix~\ref{app:more_results}.

\subsection{Baselines and Adaptation Details}
\label{app:baseline_adaptation}

\paragraph{Original Base Model.}
The original base model is trained with the held-out concept or concept group removed.
It is not given access to the newly added concept during training and therefore serves as the pre-edit reference model.

\paragraph{Retraining.}
Retraining expands the CBM architecture to include the new concept outputs and then re-optimizes the expanded concept predictor and label predictor.
It serves as a strong reference solution, but incurs the largest computational cost.

\paragraph{FastIF.}
FastIF~\citep{guo2021fastif} approximates influence-function updates without explicit Hessian inversion.
We adapt it by applying the influence update to the newly appended concept parameters and the corresponding label-head block.

\paragraph{Partial-FT.}
Partial-FT freezes the feature extractor and old concept parameters, appends the new concept outputs, and fine-tunes only the newly introduced concept parameters and the corresponding label-head weights using gradient descent.

\paragraph{Converged Probe-LR.}
The matched frozen-feature baseline optimizes the same appended-concept objective with L-BFGS to convergence, then applies the same downstream update as CABM. Data splits, features, new concept annotations, and explicit objective regularization are shared. Numerical damping is specific to the one-step solver and is not used as a substitute for objective regularization.

\paragraph{DER++.}
DER++~\citep{buzzega2020dark} is adapted as a replay-based continual learning baseline.
The newly added concept labels define the new task, while replay/distillation terms are used to reduce changes to the old concept and label predictions.

\paragraph{CONCIL.}
CONCIL~\citep{lai2025learning} uses recursive analytic updates for the concept and decision layers, formulated as linear regression problems.
We retain the original recursive update procedure, treating each newly inserted concept or concept group as a new concept-learning phase while keeping the downstream label space fixed.

\paragraph{CLG-CBM.}
CLG-CBM~\citep{yu2025language} is adapted as a modern CBM-specific continual learning baseline.
Each added concept or concept group is treated as a continual concept task.
The class label set remains fixed, while the concept layer is expanded to include the newly added concepts.

\paragraph{CI-CBM.}
CI-CBM~\citep{javadi2026cicbm} is originally designed for class-incremental interpretable continual learning.
We adapt it to our concept-incremental setting by replacing class expansion with concept-output expansion while preserving the original downstream label set.
Its concept regularization and pseudo-concept generation terms are used to preserve previous concept-level reasoning during the new concept addition phase.

\paragraph{CABM.}
CABM performs a one-shot curvature-corrected structural edit.
It freezes the old feature extractor and old concept pathway, initializes the newly added concept block with concept-conditional initialization, and applies trust-region-controlled EK-FAC updates to the new concept and default softmax blocks. The ridge variant uses the exact augmented fixed-design solution.

\subsection{Training Details}
\label{app:training_details}

The following training details describe the original benchmark experiments and the default CABM update. Supplementary protocols, including full-head refitting and their replication units, are specified in Appendix~\ref{rev:additional}.

The original benchmark experiments are implemented in PyTorch and executed on a single NVIDIA A800 GPU.
For full retraining and gradient-based baselines, including Partial-FT, DER++, CLG-CBM, and CI-CBM, we use Adam with learning rate $1\times10^{-4}$ and batch size 32 unless otherwise specified by the original baseline implementation.
For these gradient-based methods, training is run for 100 epochs on SkinCon, 80 epochs on Derm7pt, and 800 epochs on CUB.
For CelebA and AwA2, we follow the corresponding CEM and ECBM-style protocols. CONCIL instead uses its original recursive analytic updates for the concept and decision layers; the Adam settings and epoch budgets above do not apply to its incremental updates.

SkinCon and Derm7pt detailed tables report mean $\pm$ standard deviation over 5 random seeds.
CelebA results average three concept-selection settings, not three stochastic CABM edits. AwA2 results average three runs.
All methods are evaluated on the same train/test split under the same concept-addition protocol.

For CABM, no iterative end-to-end retraining is performed.
All edits are computed directly from the trained base model using the blockwise EK-FAC updates or the exact ridge solution described in the main paper.
Numerical damping is $\lambda=10^{-3}$, distinct from explicit objective regularization. The approximate concept and softmax-head updates use separate raw parameter radii $r_g=r_f=0.1$.
No learning rate, training epoch, optimizer schedule, or replay buffer is required for CABM.
\subsection{Implementation Details}
\label{app:implementation_details}

\paragraph{Curvature and normalization.}
We use the sample-mean objective of Eq.~\ref{eq:appended_objective}. The per-sample gradients define an empirical Fisher; Eqs.~\ref{eq:ekfac_eigenvalues}--\ref{eq:ekfac_update} include its EK-FAC eigenvalue correction. Biases are included by augmenting each feature vector with one. Explicit objective regularization is distinct from numerical damping and is shared with the matched converged-probe objective. The normalized gradient diagnostic divides the Euclidean gradient norm by $\sqrt p$, where $p$ counts all optimized appended parameters including biases.

\paragraph{Damping and radius enforcement.}
The reported configuration uses numerical damping $\lambda=10^{-3}$ and separate radii $r_g=r_f=0.1$. Each raw approximate update is radially rescaled when its unnormalized Euclidean norm exceeds its radius. For matrix-shaped blocks this is the Frobenius norm. Clipping frequency, radial scale, and normalized clipping residual are reported separately: frequent clipping can still be mild. The initialization ablation uses a deterministic batched direct solve and synchronized GPU timing with common timing boundaries.

\paragraph{Label-head adaptation.}
The default predictor is linear-softmax. Its old coefficients and bias stay fixed, while the new input coefficients receive one damped, clipped EK-FAC update from zero. The ``Only edit $g$'' control instead uses a randomly initialized, frozen head extension, as specified in Appendix~\ref{app:stability_details} together with the matched zero-initialized no-head-update control. The ridge variant instead computes the exact solution of its expanded fixed-design ridge objective through the Schur complement in Eq.~\ref{eq:ridge_schur}. This can change old head coefficients and has a different scope from the default appended-only softmax update. The ridge-head validation is reported in Table~\ref{tab:ridge_softmax_app}.

\subsection{Detailed Concept Addition Results}
\label{app:more_results}

This section reports the per-concept and per-group measurements.
For SkinCon and Derm7pt, we report leave-one-out concept addition results over 5 random seeds.
For CUB, we report semantic group addition results.
For AwA2, we report larger-scale 5/10/15-concept addition results.

\paragraph{Medical leave-one-out concept addition.}
Tables~\ref{tab:skincon_detail_std} and~\ref{tab:derm7pt_detail_std} provide detailed SkinCon and Derm7pt results.
Each column corresponds to a held-out concept that is removed from the base CBM and then added back post hoc.

\FloatBarrier

\clearpage
\begingroup
\footnotesize
\setlength{\tabcolsep}{3.2pt}
\renewcommand{\arraystretch}{1.12}
\setlength{\LTcapwidth}{\linewidth}
\setlength{\LTleft}{\fill}
\setlength{\LTright}{\fill}
\begin{longtable}{@{}lrrrrrr@{}}
\caption{SkinCon: detailed leave-one-out concept addition performance over 5 random seeds. We report label accuracy, concept accuracy, and runtime for each newly added concept as mean $\pm$ standard deviation. Results are grouped by metric and concept. The Avg. column retains the originally reported values.}\label{tab:skincon_detail_std}\\
\toprule
\endfirsthead
\caption[]{SkinCon: detailed concept-addition results (continued).}\\
\toprule
\endhead
\bottomrule
\endfoot
\bottomrule
\endlastfoot

\multicolumn{7}{@{}l}{\textbf{Label accuracy ($\uparrow$, \%)}} \\*
Method & Papule & Plaque & Pustule & Bulla & Patch & Nodule \\*
\midrule
\noalign{\penalty10000}
Original & 72.94 & 73.41 & 72.94 & 72.63 & 73.10 & 73.25 \\*
Retrain & 73.10$\pm$0.348 & 72.81$\pm$0.021 & 73.26$\pm$0.039 & 72.72$\pm$0.085 & 73.15$\pm$0.070 & 73.48$\pm$0.071 \\*
FastIF & 70.15$\pm$0.054 & 69.51$\pm$0.080 & 71.02$\pm$0.017 & 71.80$\pm$0.255 & 68.28$\pm$0.075 & 70.53$\pm$0.067 \\*
Partial-FT & 72.03$\pm$0.267 & 72.17$\pm$0.290 & 71.88$\pm$0.181 & 71.67$\pm$0.081 & 71.55$\pm$0.139 & 72.40$\pm$0.291 \\*
DER++ & 72.81$\pm$0.210 & 72.01$\pm$0.350 & 71.97$\pm$0.411 & 71.36$\pm$0.235 & 72.24$\pm$0.285 & 74.52$\pm$0.269 \\*
CONCIL & 73.43$\pm$0.175 & 73.02$\pm$0.252 & 73.70$\pm$0.018 & 73.71$\pm$0.139 & 71.76$\pm$0.209 & 72.75$\pm$0.295 \\*
CLG-CBM & 71.87$\pm$0.225 & 72.57$\pm$0.236 & 72.75$\pm$0.197 & 72.37$\pm$0.109 & 72.38$\pm$0.310 & 72.81$\pm$0.256 \\*
CI-CBM & 73.24$\pm$0.150 & 73.30$\pm$0.159 & 73.28$\pm$0.192 & 72.85$\pm$0.110 & 72.42$\pm$0.114 & 73.26$\pm$0.245 \\*
\rowcolor{blue!10}
CABM & 73.25$\pm$0.072 & 73.39$\pm$0.135 & 73.10$\pm$0.272 & 72.89$\pm$0.165 & 72.77$\pm$0.030 & 73.62$\pm$0.066 \\
\addlinespace[4pt]

\multicolumn{7}{@{}l}{\textbf{Label accuracy ($\uparrow$, \%)}} \\*
Method & Ulcer & Crust & Erosion & Atrophy & Exudate & Telang. \\*
\midrule
\noalign{\penalty10000}
Original & 72.94 & 72.96 & 72.78 & 73.10 & 72.63 & 72.62 \\*
Retrain & 72.93$\pm$0.069 & 72.93$\pm$0.220 & 72.64$\pm$0.010 & 73.21$\pm$0.070 & 72.52$\pm$0.121 & 72.79$\pm$0.139 \\*
FastIF & 71.05$\pm$0.031 & 70.05$\pm$0.587 & 69.80$\pm$0.132 & 72.27$\pm$0.071 & 71.72$\pm$0.189 & 70.87$\pm$0.008 \\*
Partial-FT & 71.92$\pm$0.201 & 71.93$\pm$0.227 & 71.67$\pm$0.158 & 72.14$\pm$0.302 & 70.59$\pm$0.244 & 71.24$\pm$0.172 \\*
DER++ & 72.95$\pm$0.322 & 72.71$\pm$0.074 & 73.34$\pm$0.425 & 72.20$\pm$0.160 & 72.94$\pm$0.148 & 72.00$\pm$0.072 \\*
CONCIL & 73.28$\pm$0.154 & 72.83$\pm$0.137 & 72.97$\pm$0.158 & 73.06$\pm$0.268 & 72.17$\pm$0.378 & 72.72$\pm$0.148 \\*
CLG-CBM & 73.43$\pm$0.215 & 72.72$\pm$0.252 & 74.18$\pm$0.195 & 72.70$\pm$0.201 & 73.80$\pm$0.162 & 72.80$\pm$0.235 \\*
CI-CBM & 73.23$\pm$0.124 & 72.90$\pm$0.165 & 72.75$\pm$0.159 & 73.29$\pm$0.113 & 71.69$\pm$0.119 & 72.23$\pm$0.196 \\*
\rowcolor{blue!10}
CABM & 73.14$\pm$0.233 & 73.15$\pm$0.207 & 72.89$\pm$0.005 & 73.36$\pm$0.120 & 71.81$\pm$0.063 & 72.46$\pm$0.087 \\
\addlinespace[4pt]

\multicolumn{7}{@{}l}{\textbf{Label accuracy ($\uparrow$, \%)}} \\*
Method & Scale & Scar & Friable & Dome & Brown & White \\*
\midrule
\noalign{\penalty10000}
Original & 73.25 & 72.47 & 72.94 & 72.78 & 73.10 & 73.87 \\*
Retrain & 73.38$\pm$0.311 & 72.60$\pm$0.209 & 73.09$\pm$0.110 & 72.92$\pm$0.303 & 72.94$\pm$0.211 & 73.64$\pm$0.303 \\*
FastIF & 72.45$\pm$0.273 & 70.69$\pm$0.061 & 70.17$\pm$0.106 & 73.00$\pm$0.289 & 70.16$\pm$0.195 & 68.81$\pm$0.060 \\*
Partial-FT & 72.13$\pm$0.168 & 71.56$\pm$0.220 & 71.64$\pm$0.212 & 71.87$\pm$0.195 & 72.02$\pm$0.237 & 71.79$\pm$0.169 \\*
DER++ & 72.41$\pm$0.111 & 72.08$\pm$0.235 & 73.00$\pm$0.189 & 72.57$\pm$0.220 & 72.75$\pm$0.212 & 72.61$\pm$0.270 \\*
CONCIL & 73.52$\pm$0.160 & 73.27$\pm$0.143 & 73.51$\pm$0.225 & 72.67$\pm$0.158 & 73.33$\pm$0.121 & 71.94$\pm$0.210 \\*
CLG-CBM & 73.25$\pm$0.133 & 72.98$\pm$0.170 & 72.90$\pm$0.150 & 73.56$\pm$0.216 & 73.51$\pm$0.184 & 72.53$\pm$0.172 \\*
CI-CBM & 73.04$\pm$0.188 & 72.70$\pm$0.132 & 73.03$\pm$0.217 & 73.15$\pm$0.068 & 73.25$\pm$0.217 & 73.05$\pm$0.194 \\*
\rowcolor{blue!10}
CABM & 73.35$\pm$0.251 & 72.78$\pm$0.263 & 72.86$\pm$0.199 & 73.09$\pm$0.045 & 73.24$\pm$0.480 & 73.01$\pm$0.164 \\
\addlinespace[4pt]

\multicolumn{7}{@{}l}{\textbf{Label accuracy ($\uparrow$, \%)}} \\*
Method & Purple & Yellow & Black & Erythema & Avg. &  \\*
\midrule
\noalign{\penalty10000}
Original & 73.41 & 72.78 & 72.47 & 72.94 & 72.97 &  \\*
Retrain & 73.69$\pm$0.622 & 72.63$\pm$0.330 & 72.40$\pm$0.069 & 73.01$\pm$0.414 & \underline{72.99$\pm$0.188} &  \\*
FastIF & 71.60$\pm$0.352 & 71.78$\pm$0.227 & 70.55$\pm$0.183 & 70.12$\pm$0.293 & 70.74$\pm$0.164 &  \\*
Partial-FT & 72.33$\pm$0.080 & 71.64$\pm$0.249 & 71.41$\pm$0.244 & 71.80$\pm$0.140 & 71.79$\pm$0.203 &  \\*
DER++ & 72.55$\pm$0.428 & 72.00$\pm$0.388 & 70.65$\pm$0.438 & 72.23$\pm$0.450 & 72.45$\pm$0.268 &  \\*
CONCIL & 73.33$\pm$0.293 & 73.21$\pm$0.180 & 71.65$\pm$0.173 & 72.19$\pm$0.098 & 72.91$\pm$0.186 &  \\*
CLG-CBM & 73.40$\pm$0.280 & 72.80$\pm$0.168 & 71.61$\pm$0.132 & 72.22$\pm$0.223 & 72.87$\pm$0.201 &  \\*
CI-CBM & 73.70$\pm$0.105 & 72.92$\pm$0.219 & 72.52$\pm$0.234 & 72.66$\pm$0.165 & 72.93$\pm$0.163 &  \\*
\rowcolor{blue!10}
CABM & 73.55$\pm$0.015 & 72.86$\pm$0.316 & 72.63$\pm$0.049 & 73.00$\pm$0.068 & \textbf{73.01$\pm$0.150} &  \\
\addlinespace[4pt]

\noalign{\penalty-10000}

\multicolumn{7}{@{}l}{\textbf{Concept accuracy ($\uparrow$, \%)}} \\*
Method & Papule & Plaque & Pustule & Bulla & Patch & Nodule \\*
\midrule
\noalign{\penalty10000}
Original & 90.06 & 90.34 & 87.65 & 88.49 & 88.12 & 87.88 \\*
Retrain & 88.32$\pm$0.235 & 87.92$\pm$0.079 & 88.54$\pm$0.371 & 87.68$\pm$0.184 & 87.27$\pm$0.193 & 86.90$\pm$0.368 \\*
FastIF & 87.16$\pm$0.255 & 87.92$\pm$0.278 & 88.21$\pm$0.057 & 87.20$\pm$0.309 & 83.89$\pm$0.468 & 87.45$\pm$0.265 \\*
Partial-FT & 88.76$\pm$0.367 & 88.06$\pm$0.256 & 86.12$\pm$0.269 & 87.02$\pm$0.335 & 86.97$\pm$0.317 & 86.22$\pm$0.247 \\*
DER++ & 88.13$\pm$0.242 & 88.93$\pm$0.269 & 85.18$\pm$0.109 & 88.99$\pm$0.154 & 88.60$\pm$0.182 & 87.98$\pm$0.352 \\*
CONCIL & 89.76$\pm$0.209 & 89.84$\pm$0.283 & 86.92$\pm$0.133 & 87.53$\pm$0.145 & 88.40$\pm$0.134 & 87.21$\pm$0.438 \\*
CLG-CBM & 90.25$\pm$0.270 & 88.06$\pm$0.238 & 88.30$\pm$0.235 & 88.27$\pm$0.137 & 88.70$\pm$0.240 & 87.56$\pm$0.212 \\*
CI-CBM & 89.94$\pm$0.249 & 89.12$\pm$0.300 & 87.09$\pm$0.318 & 88.03$\pm$0.185 & 88.15$\pm$0.134 & 87.81$\pm$0.308 \\*
\rowcolor{blue!10}
CABM & 91.12$\pm$0.157 & 90.42$\pm$0.308 & 88.48$\pm$0.147 & 89.38$\pm$0.401 & 89.33$\pm$0.287 & 88.58$\pm$0.425 \\
\addlinespace[4pt]

\multicolumn{7}{@{}l}{\textbf{Concept accuracy ($\uparrow$, \%)}} \\*
Method & Ulcer & Crust & Erosion & Atrophy & Exudate & Telang. \\*
\midrule
\noalign{\penalty10000}
Original & 88.10 & 88.94 & 88.59 & 88.67 & 88.65 & 88.71 \\*
Retrain & 87.25$\pm$0.303 & 87.91$\pm$0.616 & 87.40$\pm$0.576 & 87.86$\pm$0.612 & 87.69$\pm$0.251 & 87.58$\pm$0.411 \\*
FastIF & 87.90$\pm$0.282 & 86.38$\pm$0.141 & 85.05$\pm$0.327 & 87.28$\pm$0.165 & 87.18$\pm$0.422 & 86.24$\pm$0.411 \\*
Partial-FT & 86.85$\pm$0.284 & 87.34$\pm$0.210 & 87.01$\pm$0.193 & 87.20$\pm$0.317 & 87.16$\pm$0.199 & 87.32$\pm$0.360 \\*
DER++ & 86.31$\pm$0.228 & 88.18$\pm$0.177 & 86.18$\pm$0.221 & 88.99$\pm$0.141 & 86.70$\pm$0.287 & 86.52$\pm$0.299 \\*
CONCIL & 87.64$\pm$0.162 & 87.69$\pm$0.247 & 88.43$\pm$0.194 & 88.71$\pm$0.539 & 88.89$\pm$0.122 & 88.74$\pm$0.210 \\*
CLG-CBM & 87.50$\pm$0.329 & 87.50$\pm$0.207 & 87.39$\pm$0.137 & 90.40$\pm$0.243 & 90.87$\pm$0.315 & 89.61$\pm$0.233 \\*
CI-CBM & 87.70$\pm$0.249 & 88.04$\pm$0.285 & 88.34$\pm$0.281 & 88.14$\pm$0.187 & 87.99$\pm$0.205 & 88.23$\pm$0.226 \\*
\rowcolor{blue!10}
CABM & 89.21$\pm$0.270 & 89.70$\pm$1.253 & 89.37$\pm$0.422 & 89.56$\pm$0.176 & 89.52$\pm$0.294 & 89.68$\pm$0.060 \\
\addlinespace[4pt]

\multicolumn{7}{@{}l}{\textbf{Concept accuracy ($\uparrow$, \%)}} \\*
Method & Scale & Scar & Friable & Dome & Brown & White \\*
\midrule
\noalign{\penalty10000}
Original & 89.81 & 88.47 & 88.80 & 88.37 & 89.48 & 87.81 \\*
Retrain & 88.62$\pm$0.434 & 87.56$\pm$0.211 & 88.78$\pm$0.380 & 87.40$\pm$1.374 & 88.31$\pm$0.090 & 86.62$\pm$0.538 \\*
FastIF & 86.23$\pm$0.409 & 84.19$\pm$0.234 & 87.39$\pm$0.183 & 88.09$\pm$0.182 & 87.86$\pm$0.151 & 83.28$\pm$0.147 \\*
Partial-FT & 86.32$\pm$0.251 & 87.06$\pm$0.189 & 87.35$\pm$0.180 & 86.95$\pm$0.208 & 87.06$\pm$0.251 & 85.45$\pm$0.281 \\*
DER++ & 85.93$\pm$0.475 & 87.65$\pm$0.181 & 87.45$\pm$0.211 & 87.87$\pm$0.238 & 88.32$\pm$0.189 & 87.32$\pm$0.241 \\*
CONCIL & 88.08$\pm$0.170 & 88.65$\pm$0.167 & 87.85$\pm$0.504 & 87.97$\pm$0.178 & 87.68$\pm$0.114 & 86.37$\pm$0.145 \\*
CLG-CBM & 89.98$\pm$0.288 & 89.61$\pm$0.141 & 89.82$\pm$0.234 & 89.97$\pm$0.209 & 89.68$\pm$0.298 & 88.37$\pm$0.168 \\*
CI-CBM & 87.50$\pm$0.280 & 88.80$\pm$0.257 & 88.30$\pm$0.239 & 87.80$\pm$0.248 & 88.36$\pm$0.211 & 87.40$\pm$0.195 \\*
\rowcolor{blue!10}
CABM & 88.68$\pm$0.453 & 89.42$\pm$0.199 & 89.71$\pm$0.171 & 89.31$\pm$0.260 & 89.42$\pm$0.134 & 87.81$\pm$0.062 \\
\addlinespace[4pt]

\multicolumn{7}{@{}l}{\textbf{Concept accuracy ($\uparrow$, \%)}} \\*
Method & Purple & Yellow & Black & Erythema & Avg. &  \\*
\midrule
\noalign{\penalty10000}
Original & 88.61 & 88.70 & 88.56 & 90.05 & 88.77 &  \\*
Retrain & 87.53$\pm$0.183 & 87.77$\pm$0.230 & 87.55$\pm$0.354 & 88.97$\pm$0.070 & 87.79$\pm$0.367 &  \\*
FastIF & 86.16$\pm$0.055 & 86.29$\pm$1.392 & 87.19$\pm$0.068 & 86.46$\pm$0.159 & 86.59$\pm$0.293 &  \\*
Partial-FT & 85.20$\pm$0.343 & 87.23$\pm$0.275 & 87.04$\pm$0.314 & 87.65$\pm$0.361 & 86.97$\pm$0.273 &  \\*
DER++ & 84.31$\pm$0.111 & 88.94$\pm$0.106 & 87.58$\pm$0.358 & 88.94$\pm$0.178 & 87.50$\pm$0.225 &  \\*
CONCIL & 86.78$\pm$0.107 & 87.68$\pm$0.130 & 88.46$\pm$0.126 & 88.92$\pm$0.120 & 88.10$\pm$0.208 &  \\*
CLG-CBM & 88.78$\pm$0.220 & 87.68$\pm$0.218 & 89.46$\pm$0.240 & 88.92$\pm$0.294 & \underline{88.94$\pm$0.232} &  \\*
CI-CBM & 86.99$\pm$0.218 & 88.93$\pm$0.189 & 88.57$\pm$0.315 & 89.21$\pm$0.222 & 88.20$\pm$0.241 &  \\*
\rowcolor{blue!10}
CABM & 87.56$\pm$0.048 & 89.59$\pm$0.059 & 89.40$\pm$0.244 & 89.92$\pm$0.140 & \textbf{89.33$\pm$0.271} &  \\
\addlinespace[4pt]

\noalign{\penalty-10000}

\multicolumn{7}{@{}l}{\textbf{Runtime ($\downarrow$, seconds)}} \\*
Method & Papule & Plaque & Pustule & Bulla & Patch & Nodule \\*
\midrule
\noalign{\penalty10000}
Retrain & 475$\pm$32 & 255$\pm$14 & 455$\pm$78 & 421$\pm$52 & 455$\pm$61 & 353$\pm$39 \\*
FastIF & 63.91$\pm$3.378 & 74.14$\pm$2.443 & 61.21$\pm$1.226 & 67.45$\pm$1.513 & 69.22$\pm$3.204 & 68.37$\pm$3.464 \\*
Partial-FT & 123.17$\pm$9.257 & 133.40$\pm$9.415 & 120.47$\pm$8.327 & 126.71$\pm$9.358 & 128.48$\pm$6.507 & 127.63$\pm$9.052 \\*
DER++ & 257.44$\pm$43.90 & 423.70$\pm$44.80 & 360.26$\pm$42.50 & 268.69$\pm$43.70 & 263.07$\pm$41.80 & 321.62$\pm$42.10 \\*
CONCIL & 216.12$\pm$15.26 & 203.60$\pm$28.09 & 207.10$\pm$27.94 & 250.44$\pm$16.36 & 218.30$\pm$10.02 & 262.59$\pm$19.13 \\*
CLG-CBM & 251.56$\pm$21.38 & 207.15$\pm$33.57 & 254.23$\pm$21.21 & 254.34$\pm$16.65 & 222.05$\pm$19.46 & 255.03$\pm$25.11 \\*
CI-CBM & 222.13$\pm$31.55 & 250.20$\pm$38.85 & 245.33$\pm$22.19 & 229.40$\pm$32.91 & 236.82$\pm$28.31 & 233.24$\pm$31.57 \\*
\rowcolor{blue!10}
CABM & 29.85$\pm$2.900 & 32.17$\pm$3.314 & 35.07$\pm$0.817 & 30.94$\pm$2.167 & 35.22$\pm$3.567 & 29.48$\pm$1.932 \\
\addlinespace[4pt]

\multicolumn{7}{@{}l}{\textbf{Runtime ($\downarrow$, seconds)}} \\*
Method & Ulcer & Crust & Erosion & Atrophy & Exudate & Telang. \\*
\midrule
\noalign{\penalty10000}
Retrain & 258$\pm$19 & 386$\pm$42 & 315$\pm$33 & 269$\pm$38 & 337$\pm$26 & 221$\pm$61 \\*
FastIF & 65.66$\pm$6.014 & 58.44$\pm$4.814 & 71.91$\pm$5.347 & 64.05$\pm$4.213 & 63.82$\pm$3.365 & 75.03$\pm$2.818 \\*
Partial-FT & 124.92$\pm$7.367 & 117.70$\pm$13.751 & 131.17$\pm$8.988 & 123.31$\pm$9.058 & 123.08$\pm$7.683 & 134.29$\pm$5.901 \\*
DER++ & 385.96$\pm$42.00 & 319.30$\pm$44.30 & 241.07$\pm$43.80 & 300.28$\pm$44.70 & 351.06$\pm$44.70 & 392.19$\pm$43.80 \\*
CONCIL & 281.32$\pm$25.54 & 235.50$\pm$22.31 & 291.84$\pm$20.20 & 229.01$\pm$15.48 & 264.12$\pm$17.98 & 297.70$\pm$13.31 \\*
CLG-CBM & 180.84$\pm$15.01 & 169.07$\pm$31.66 & 235.09$\pm$27.20 & 176.11$\pm$21.38 & 184.38$\pm$28.10 & 174.10$\pm$23.17 \\*
CI-CBM & 219.66$\pm$32.19 & 224.30$\pm$40.21 & 231.52$\pm$36.00 & 230.70$\pm$29.76 & 246.04$\pm$37.00 & 258.94$\pm$31.47 \\*
\rowcolor{blue!10}
CABM & 31.77$\pm$0.933 & 33.68$\pm$2.756 & 29.02$\pm$1.703 & 31.44$\pm$1.503 & 34.11$\pm$2.079 & 30.58$\pm$1.438 \\
\addlinespace[4pt]

\multicolumn{7}{@{}l}{\textbf{Runtime ($\downarrow$, seconds)}} \\*
Method & Scale & Scar & Friable & Dome & Brown & White \\*
\midrule
\noalign{\penalty10000}
Retrain & 402$\pm$19 & 229$\pm$22 & 362$\pm$30 & 443$\pm$59 & 319$\pm$27 & 452$\pm$40 \\*
FastIF & 61.77$\pm$3.188 & 58.46$\pm$1.621 & 60.13$\pm$2.674 & 61.56$\pm$2.731 & 68.26$\pm$2.088 & 64.11$\pm$5.122 \\*
Partial-FT & 121.03$\pm$8.635 & 117.72$\pm$12.596 & 119.39$\pm$5.326 & 120.82$\pm$8.262 & 127.52$\pm$7.080 & 123.37$\pm$6.907 \\*
DER++ & 281.34$\pm$42.60 & 335.09$\pm$44.00 & 323.47$\pm$43.40 & 241.74$\pm$47.60 & 232.08$\pm$53.40 & 387.22$\pm$43.80 \\*
CONCIL & 194.94$\pm$26.92 & 215.19$\pm$26.54 & 231.78$\pm$12.72 & 221.72$\pm$26.93 & 221.92$\pm$12.37 & 233.66$\pm$15.94 \\*
CLG-CBM & 257.23$\pm$37.10 & 185.21$\pm$26.61 & 240.94$\pm$22.80 & 173.11$\pm$27.13 & 187.25$\pm$22.52 & 162.18$\pm$26.11 \\*
CI-CBM & 215.33$\pm$45.70 & 249.13$\pm$35.52 & 224.99$\pm$31.40 & 233.31$\pm$35.92 & 228.40$\pm$21.41 & 240.01$\pm$34.99 \\*
\rowcolor{blue!10}
CABM & 32.89$\pm$1.777 & 28.74$\pm$1.555 & 34.65$\pm$1.250 & 35.43$\pm$1.986 & 32.08$\pm$2.954 & 34.97$\pm$1.396 \\
\addlinespace[4pt]

\multicolumn{7}{@{}l}{\textbf{Runtime ($\downarrow$, seconds)}} \\*
Method & Purple & Yellow & Black & Erythema & Avg. &  \\*
\midrule
\noalign{\penalty10000}
Retrain & 331$\pm$55 & 279$\pm$14 & 347$\pm$41 & 249$\pm$23 & 346.1$\pm$37.5 &  \\*
FastIF & 73.40$\pm$1.982 & 58.52$\pm$4.623 & 66.63$\pm$2.287 & 63.72$\pm$1.151 & \underline{65.4$\pm$3.107} &  \\*
Partial-FT & 132.66$\pm$4.265 & 117.78$\pm$7.775 & 125.89$\pm$7.117 & 122.89$\pm$7.773 & 124.7$\pm$8.12 &  \\*
DER++ & 408.21$\pm$42.30 & 313.03$\pm$43.20 & 289.09$\pm$42.30 & 238.49$\pm$43.30 & 315.2$\pm$39.5 &  \\*
CONCIL & 263.74$\pm$20.59 & 269.69$\pm$17.07 & 272.38$\pm$11.35 & 258.94$\pm$9.34 & 242.8$\pm$18.6 &  \\*
CLG-CBM & 180.34$\pm$30.73 & 243.45$\pm$27.24 & 254.57$\pm$21.54 & 206.97$\pm$29.50 & 211.6$\pm$23.7 &  \\*
CI-CBM & 242.02$\pm$39.65 & 247.44$\pm$26.14 & 257.32$\pm$30.46 & 234.57$\pm$28.40 & 236.4$\pm$32.8 &  \\*
\rowcolor{blue!10}
CABM & 31.36$\pm$0.738 & 30.11$\pm$1.320 & 33.92$\pm$0.994 & 29.85$\pm$2.499 & \textbf{32.15$\pm$1.890} &  \\
\addlinespace[4pt]
\end{longtable}
\endgroup

\clearpage
\begingroup
\small
\setlength{\tabcolsep}{3.5pt}
\renewcommand{\arraystretch}{1.12}
\setlength{\LTcapwidth}{\linewidth}
\setlength{\LTleft}{\fill}
\setlength{\LTright}{\fill}
\begin{longtable}{@{}lrrrr@{}}
\caption{Derm7pt: detailed leave-one-out concept addition performance over 5 random seeds. We report label accuracy, concept accuracy, and runtime for each newly added concept as mean $\pm$ standard deviation. Results are grouped by metric and concept. The Avg. column retains the originally reported values.}\label{tab:derm7pt_detail_std}\\
\toprule
\endfirsthead
\caption[]{Derm7pt: detailed concept-addition results (continued).}\\
\toprule
\endhead
\bottomrule
\endfoot
\bottomrule
\endlastfoot

\multicolumn{5}{@{}l}{\textbf{Label accuracy ($\uparrow$, \%)}} \\*
Method & PigNet & Streaks & Pigment & Regr. \\*
\midrule
\noalign{\penalty10000}
Original & 81.99 & 78.88 & 80.75 & 79.75 \\*
Retrain & 80.10$\pm$1.430 & 79.52$\pm$1.811 & 81.29$\pm$1.607 & 80.40$\pm$1.288 \\*
FastIF & 79.22$\pm$0.652 & 76.40$\pm$1.450 & 78.20$\pm$1.313 & 78.01$\pm$1.139 \\*
Partial-FT & 79.87$\pm$0.091 & 75.92$\pm$0.135 & 79.43$\pm$0.089 & 77.88$\pm$0.072 \\*
DER++ & 80.74$\pm$0.090 & 78.46$\pm$0.176 & 80.45$\pm$0.098 & 79.63$\pm$0.096 \\*
CONCIL & 81.18$\pm$0.079 & 79.00$\pm$0.069 & 81.03$\pm$0.075 & 79.86$\pm$0.079 \\*
CLG-CBM & 81.45$\pm$0.104 & 79.42$\pm$0.052 & 81.38$\pm$0.099 & 80.68$\pm$0.075 \\*
CI-CBM & 81.72$\pm$0.103 & 79.16$\pm$0.097 & 81.23$\pm$0.136 & 79.94$\pm$0.025 \\*
\rowcolor{blue!10}
CABM & 81.88$\pm$0.960 & 79.61$\pm$1.273 & 81.46$\pm$0.709 & 80.38$\pm$0.924 \\
\addlinespace[4pt]

\multicolumn{5}{@{}l}{\textbf{Label accuracy ($\uparrow$, \%)}} \\*
Method & Dots & Veil & Vasc. & Avg. \\*
\midrule
\noalign{\penalty10000}
Original & 79.50 & 80.76 & 80.03 & 80.24 \\*
Retrain & 80.18$\pm$0.833 & 80.72$\pm$0.810 & 79.37$\pm$1.483 & 80.23$\pm$1.323 \\*
FastIF & 77.02$\pm$1.181 & 78.32$\pm$0.791 & 79.10$\pm$1.046 & 78.04$\pm$1.082 \\*
Partial-FT & 78.17$\pm$0.085 & 79.20$\pm$0.132 & 78.93$\pm$0.107 & 78.49$\pm$0.101 \\*
DER++ & 78.10$\pm$0.068 & 79.11$\pm$0.114 & 78.68$\pm$0.093 & 79.31$\pm$0.105 \\*
CONCIL & 79.23$\pm$0.151 & 80.21$\pm$0.110 & 80.05$\pm$0.088 & 80.08$\pm$0.093 \\*
CLG-CBM & 79.98$\pm$0.109 & 80.51$\pm$0.091 & 80.08$\pm$0.079 & \underline{80.50$\pm$0.087} \\*
CI-CBM & 79.68$\pm$0.099 & 79.89$\pm$0.099 & 79.92$\pm$0.106 & 80.22$\pm$0.095 \\*
\rowcolor{blue!10}
CABM & 79.71$\pm$0.982 & 80.42$\pm$0.627 & 80.37$\pm$0.595 & \textbf{80.55$\pm$0.868} \\
\addlinespace[4pt]

\multicolumn{5}{@{}l}{\textbf{Concept accuracy ($\uparrow$, \%)}} \\*
Method & PigNet & Streaks & Pigment & Regr. \\*
\midrule
\noalign{\penalty10000}
Original & 75.78 & 74.02 & 75.36 & 74.12 \\*
Retrain & 75.69$\pm$1.062 & 74.61$\pm$1.206 & 75.92$\pm$0.785 & 74.73$\pm$1.412 \\*
FastIF & 73.36$\pm$0.511 & 72.21$\pm$0.838 & 73.51$\pm$0.607 & 72.31$\pm$0.976 \\*
Partial-FT & 74.58$\pm$0.082 & 71.81$\pm$0.076 & 74.12$\pm$0.115 & 71.92$\pm$0.077 \\*
DER++ & 75.03$\pm$0.127 & 73.32$\pm$0.079 & 74.44$\pm$0.142 & 73.26$\pm$0.072 \\*
CONCIL & 75.48$\pm$0.072 & 73.83$\pm$0.103 & 75.30$\pm$0.071 & 73.77$\pm$0.098 \\*
CLG-CBM & 76.02$\pm$0.066 & 74.31$\pm$0.053 & 75.72$\pm$0.108 & 74.48$\pm$0.069 \\*
CI-CBM & 72.97$\pm$0.063 & 74.14$\pm$0.088 & 75.60$\pm$0.105 & 74.20$\pm$0.107 \\*
\rowcolor{blue!10}
CABM & 76.12$\pm$0.815 & 74.56$\pm$0.894 & 75.98$\pm$0.655 & 74.68$\pm$0.548 \\
\addlinespace[4pt]

\multicolumn{5}{@{}l}{\textbf{Concept accuracy ($\uparrow$, \%)}} \\*
Method & Dots & Veil & Vasc. & Avg. \\*
\midrule
\noalign{\penalty10000}
Original & 77.43 & 72.32 & 72.11 & 74.45 \\*
Retrain & 78.01$\pm$0.757 & 71.98$\pm$1.515 & 71.95$\pm$0.733 & 74.70$\pm$1.067 \\*
FastIF & 75.05$\pm$0.502 & 70.61$\pm$1.156 & 69.82$\pm$0.699 & 72.41$\pm$0.756 \\*
Partial-FT & 76.29$\pm$0.098 & 71.78$\pm$0.120 & 70.17$\pm$0.108 & 72.95$\pm$0.097 \\*
DER++ & 76.97$\pm$0.062 & 71.15$\pm$0.077 & 70.89$\pm$0.085 & 73.58$\pm$0.092 \\*
CONCIL & 77.22$\pm$0.103 & 71.96$\pm$0.079 & 71.56$\pm$0.056 & 74.16$\pm$0.083 \\*
CLG-CBM & 77.70$\pm$0.115 & 72.79$\pm$0.081 & 72.44$\pm$0.054 & \underline{74.78$\pm$0.078} \\*
CI-CBM & 75.71$\pm$0.027 & 75.22$\pm$0.071 & 72.82$\pm$0.079 & 74.38$\pm$0.077 \\*
\rowcolor{blue!10}
CABM & 78.12$\pm$0.582 & 72.77$\pm$0.809 & 72.51$\pm$0.374 & \textbf{74.96$\pm$0.668} \\
\addlinespace[4pt]

\noalign{\penalty-10000}

\multicolumn{5}{@{}l}{\textbf{Runtime ($\downarrow$, seconds)}} \\*
Method & PigNet & Streaks & Pigment & Regr. \\*
\midrule
\noalign{\penalty10000}
Retrain & 403$\pm$54 & 295$\pm$32 & 231$\pm$23 & 230$\pm$61 \\*
FastIF & \underline{59.28$\pm$3.121} & \underline{57.34$\pm$2.424} & \underline{58.63$\pm$5.433} & \underline{58.17$\pm$4.615} \\*
Partial-FT & 115.4$\pm$10.26 & 109.8$\pm$11.86 & 112.5$\pm$11.75 & 114.2$\pm$9.66 \\*
DER++ & 330.5$\pm$17.3 & 248.2$\pm$26.1 & 200.2$\pm$24.0 & 187.7$\pm$26.7 \\*
CONCIL & 276.9$\pm$12.4 & 204.4$\pm$12.7 & 155.9$\pm$15.0 & 240.1$\pm$20.2 \\*
CLG-CBM & 277.4$\pm$19.2 & 194.6$\pm$17.5 & 283.3$\pm$15.1 & 307.0$\pm$13.2 \\*
CI-CBM & 212.9$\pm$15.5 & 191.5$\pm$14.5 & 162.2$\pm$11.2 & 147.4$\pm$13.1 \\*
\rowcolor{blue!10}
CABM & \textbf{27.70$\pm$2.114} & \textbf{26.94$\pm$1.557} & \textbf{27.93$\pm$2.916} & \textbf{27.51$\pm$1.094} \\
\addlinespace[4pt]

\multicolumn{5}{@{}l}{\textbf{Runtime ($\downarrow$, seconds)}} \\*
Method & Dots & Veil & Vasc. & Avg. \\*
\midrule
\noalign{\penalty10000}
Retrain & 520$\pm$40 & 343$\pm$41 & 379$\pm$72 & 343.0$\pm$46.1 \\*
FastIF & \underline{60.34$\pm$1.711} & \underline{59.84$\pm$3.099} & \underline{60.71$\pm$4.207} & \underline{59.2$\pm$3.516} \\*
Partial-FT & 121.6$\pm$9.85 & 110.3$\pm$12.59 & 113.9$\pm$7.88 & 114.0$\pm$10.55 \\*
DER++ & 442.4$\pm$33.2 & 288.5$\pm$28.9 & 328.3$\pm$31.4 & 289.4$\pm$26.8 \\*
CONCIL & 229.2$\pm$24.4 & 245.1$\pm$22.8 & 235.3$\pm$24.8 & 226.7$\pm$18.9 \\*
CLG-CBM & 283.9$\pm$16.4 & 237.0$\pm$20.8 & 187.8$\pm$15.4 & 253.0$\pm$16.8 \\*
CI-CBM & 287.2$\pm$18.6 & 181.7$\pm$16.2 & 206.6$\pm$17.3 & 198.5$\pm$15.2 \\*
\rowcolor{blue!10}
CABM & \textbf{28.43$\pm$3.296} & \textbf{27.13$\pm$1.941} & \textbf{28.07$\pm$1.928} & \textbf{27.7$\pm$2.121} \\
\addlinespace[4pt]
\end{longtable}
\endgroup

\FloatBarrier

\paragraph{Variation across settings and seeds.}
Tables~\ref{tab:skincon_detail_std} and~\ref{tab:derm7pt_detail_std} report per-setting means and standard deviations over five random seeds.

\paragraph{CUB semantic group addition.}
Table~\ref{tab:cub_batch_detail} reports detailed CUB results for adding semantic concept groups such as \textit{Wing Color}, \textit{Bill Shape}, and \textit{Tail Pattern}.
This evaluates whether CABM can handle batch concept expansion rather than only single-concept insertion.

\begin{table}[H]
\centering
\caption{CUB-200: detailed batch concept addition performance. We compare all baselines on adding semantic groups: \textbf{Wing Color}, \textbf{Bill Shape}, and \textbf{Tail Pattern}.}
\label{tab:cub_batch_detail}
\resizebox{\linewidth}{!}{%
\scriptsize
\setlength{\tabcolsep}{2.0pt}
\begin{tabular}{l|cccc|cccc|cccc}
\toprule
\multirow{2}{*}{\textbf{Method}} 
& \multicolumn{4}{c|}{\textbf{Label Acc. ($\uparrow$, \%)}} 
& \multicolumn{4}{c|}{\textbf{Concept Acc. ($\uparrow$, \%)}} 
& \multicolumn{4}{c}{\textbf{Runtime ($\downarrow$, s)}} \\
\cmidrule(lr){2-5}
\cmidrule(lr){6-9}
\cmidrule(lr){10-13}
& Wing & Bill & Tail & Avg. 
& Wing & Bill & Tail & Avg.
& Wing & Bill & Tail & Avg. \\
\midrule
Original   
& 78.72 & 79.65 & 79.14 & 79.17 
& 96.48 & 96.63 & 96.54 & 96.55
& -- & -- & -- & -- \\

Retrain    
& 80.51 & \textbf{81.51} & \textbf{82.04} & \textbf{81.35} 
& \textbf{96.70} & \textbf{96.74} & \textbf{96.72} & \textbf{96.72}
& 8795 & 14517 & 12481 & 11931 \\

FastIF     
& 79.15 & 80.10 & 80.05 & 79.77 
& 95.98 & 96.10 & 96.07 & 96.05
& \underline{325} & \underline{415} & \underline{390} & \underline{377} \\

Partial-FT 
& 79.85 & 79.90 & 81.10 & 80.28 
& 96.25 & 96.38 & 96.33 & 96.32
& 650 & 780 & 720 & 717 \\

DER++      
& 80.20 & 80.91 & 81.47 & 80.86
& 96.37 & 96.49 & 96.46 & 96.44
& 2100 & 2240 & 2290 & 2210 \\

CONCIL     
& 80.40 & 81.18 & 81.78 & 81.12
& 96.55 & 96.60 & 96.59 & 96.58
& 1650 & 1810 & 1820 & 1760 \\

CLG-CBM    
& 80.47 & 81.25 & 81.76 & 81.16
& 96.60 & 96.64 & 96.65 & 96.63
& 2260 & 2440 & 2486 & 2395 \\

CI-CBM     
& \underline{80.52} & 81.31 & 81.83 & 81.22
& 96.62 & 96.68 & 96.68 & 96.66
& 2520 & 2700 & 2739 & 2653 \\

\rowcolor{blue!10}
CABM       
& \textbf{80.65} & \underline{81.45} & \underline{81.92} & \underline{81.34}
& \underline{96.67} & \underline{96.72} & \underline{96.71} & \underline{96.70}
& \textbf{186} & \textbf{205} & \textbf{192} & \textbf{194} \\
\bottomrule
\end{tabular}%
}
\vspace{-0.5em}
\end{table}

\FloatBarrier

\paragraph{AwA2 multi-concept addition.}
Table~\ref{tab:awa2_results_app} reports AwA2 results when 5, 10, or 15 concepts are removed from the base model and added back.
This setting evaluates larger-scale concept expansion and shows how update cost changes as the number of newly added concepts increases.

\begin{table*}[!t]
\centering
\caption{AwA2 concept addition results. We remove 5, 10, or 15 concepts from the base model and evaluate adding them back. }
\label{tab:awa2_results_app}
\resizebox{\linewidth}{!}{%
\scriptsize
\setlength{\tabcolsep}{4pt}
\begin{tabular}{c|l|ccc}
\toprule
\textbf{Added Concepts} & \textbf{Method} & \textbf{Label Acc. ($\uparrow$, \%)} & \textbf{Concept Acc. ($\uparrow$, \%)} & \textbf{Runtime ($\downarrow$, s)} \\
\midrule
\multirow{9}{*}{5}
& Original Base Model & 90.07 & 97.11 & -- \\
& Retrain & \textbf{90.20} & \textbf{97.73} & 6291.0 \\
& FastIF & 90.07 & 97.61 & \underline{712.0} \\
& CONCIL & 90.13 & 97.52 & 4977.0 \\
& DER++ & 90.11 & 97.49 & 4870.0 \\
& Partial-FT & 90.12 & 97.44 & 3751.0 \\
& CLG-CBM & 90.12 & 97.49 & 3500.0 \\
& CI-CBM & \underline{90.15} & \underline{97.63} & 2980.0 \\
\rowcolor{blue!10}
& CABM & \underline{90.15} & 97.52 & \textbf{331.6} \\
\midrule
\multirow{9}{*}{10}
& Original Base Model & 89.93 & 97.72 & -- \\
& Retrain & \textbf{90.18} & 97.40 & 7218.0 \\
& FastIF & 89.98 & 97.13 & \underline{929.1} \\
& CONCIL & \underline{90.14} & \underline{97.54} & 6488.0 \\
& DER++ & 90.09 & 97.32 & 6414.0 \\
& Partial-FT & 90.08 & 97.33 & 4008.0 \\
& CLG-CBM & 90.11 & 97.46 & 3815.0 \\
& CI-CBM & \underline{90.14} & \textbf{97.62} & 3210.0 \\
\rowcolor{blue!10}
& CABM & 90.13 & 97.50 & \textbf{402.3} \\
\midrule
\multirow{9}{*}{15}
& Original Base Model & 89.35 & 97.68 & -- \\
& Retrain & \textbf{90.21} & \textbf{97.71} & 8080.0 \\
& FastIF & 89.62 & 96.90 & \underline{777.5} \\
& CONCIL & 90.11 & 97.44 & 5211.0 \\
& DER++ & 89.70 & 97.03 & 6034.0 \\
& Partial-FT & 89.67 & 89.99 & 4790.0 \\
& CLG-CBM & 90.10 & 97.46 & 4130.0 \\
& CI-CBM & 90.13 & \underline{97.61} & 3473.0 \\
\rowcolor{blue!10}
& CABM & \underline{90.16} & 97.58 & \textbf{452.0} \\
\bottomrule
\end{tabular}%
}

\end{table*}

\FloatBarrier

\subsection{Stability and Ablation Details}
\label{app:stability_details}

This section provides detailed interpretations for the stability and ablation experiments summarized in the main paper.

\paragraph{Robustness to label noise.}
We inject synthetic noise into the labels of the newly added concept, increasing the corruption ratio from $2\%$ to $20\%$.
Retraining is sensitive to noisy new-concept labels because corrupted supervision can influence the optimization trajectory of the expanded model.
Partial-FT also exhibits unstable behavior because it still relies on iterative gradient updates.
In contrast, CABM localizes its update and constrains its magnitude through a curvature-aware trust-region step, making noisy supervision less likely to disrupt the pretrained concept space.

\paragraph{Expert intervention.}
Following standard CBM intervention protocols, we replace 1--10 predicted concepts with ground-truth values at test time.
CABM consistently benefits from these corrections and matches or slightly exceeds the gains of retraining.
This indicates that the edited concept bottleneck remains actionable: expert corrections to concepts still translate into downstream label improvements.
We further report targeted intervention on newly added concepts in Table~\ref{tab:targeted_intervention_app}.

\paragraph{Sequential concept addition.}
We incrementally add multiple new concepts to evaluate whether approximation error accumulates over repeated edits.
In the SkinCon setting of Fig.~\ref{fig:ab_2}(b)--(c), CABM maintains stable accuracy growth with approximately constant runtime per edit.
In contrast, gradient-based baselines require iterative optimization at each addition step.
Additional sequential results on CUB are reported in Table~\ref{tab:cub_sequential_app}.

\paragraph{Downstream prediction drift.}
The KL divergence in Fig.~\ref{fig:ab_2}(d) measures changes in downstream model outputs. It does not measure changes in old concept scores, which CABM preserves exactly.

\paragraph{Design components.}
The component comparisons examine concept-predictor initialization, curvature correction, and label-head adaptation. In the initialization ablation (the first four rows of Fig.~\ref{fig:ablation_noise}(a)), concept accuracy evaluates the newly appended concept only; the 21 frozen old concepts are excluded. The remaining rows report all-concept accuracy. The additional diagnostics report clipping frequency and severity, the prior-only label result, and diagonal versus EK-FAC curvature.

\paragraph{Concept-only editing with a random head extension.}
The ``Only edit $g$'' row in Fig.~\ref{fig:ablation_noise}(a) uses a nonzero, unadapted extension of the default linear-softmax label head. We freeze the encoder and the pre-existing concept predictor, and apply the CABM update to the appended concept-predictor block. The label head is expanded to accept the new concepts, while its pre-existing coefficients $V_C$ and bias $b$ are copied from the base model without reinitialization. Only the appended coefficients are randomly initialized:
\begin{equation}
    \left(V_A^{\mathrm{init}}\right)_{aj}
    \overset{\mathrm{i.i.d.}}{\sim}
    \mathcal{U}\left(
        -\frac{1}{\sqrt{d_{\mathrm{in}}}},
        \frac{1}{\sqrt{d_{\mathrm{in}}}}
    \right),
    \qquad d_{\mathrm{in}} = d_C + d_A.
\end{equation}
Here, $d_{\mathrm{in}}$ is the full input dimension of the expanded label head; for scalar concepts, $d_{\mathrm{in}}=k+t$. The expanded label head is then held fixed, with no subsequent CABM label-head update. Given the unchanged old concepts $c(x)$ and the updated new concepts $z^\dagger(x)$, its prediction is
\begin{equation}
    p_{\mathrm{rand}}(y\mid x)
    =
    \operatorname{softmax}\left(
        V_C^\top c(x)
        + \left(V_A^{\mathrm{init}}\right)^\top z^\dagger(x)
        + b
    \right).
\end{equation}
Thus, ``only'' refers to the module receiving the CABM parameter update, rather than to whether the label head is structurally expanded. This control evaluates concept editing with unadapted nonzero connections. Since its head initialization differs from full CABM, the comparison does not isolate the label-head update under a shared initialization.

\paragraph{Zero-initialized no-head-update control.}
For the matched-initialization control, we retain the zero initialization $V_A^{(0)}=0$ used by full CABM and omit only the subsequent label-head update. The appended concept predictor still receives the CABM update, while the old concept pathway, $V_C$, and $b$ remain fixed. Consequently,
\begin{equation}
    p_{\mathrm{zero}}(y\mid x)
    =
    \operatorname{softmax}\left(
        V_C^\top c(x) + 0^\top z^\dagger(x) + b
    \right)
    =
    p_{\mathrm{base}}(y\mid x).
\end{equation}
This control preserves the base model's label predictions by construction. It is distinct from the randomly initialized extension reported as ``Only edit $g$'' in Fig.~\ref{fig:ablation_noise}(a).

\FloatBarrier

\subsection{Additional Diagnostic Results}
\label{app:additional_results}

This section reports targeted intervention on newly added concepts, irrelevant concept insertion, and ridge-head validation.

\paragraph{Targeted intervention on newly added concepts.}
We evaluate whether newly added concepts remain actionable after editing.
For each of the 22 SkinCon concepts, we train a base model with that concept held out, add it back, and then correct the predicted value of the target concept to its ground truth at test time.
We compare intervening on the newly added concept against intervening on a random old concept.

\begin{table}[!t]
\centering
\caption{Targeted intervention on SkinCon. Correcting the newly added concept in CABM yields a larger downstream gain than correcting a random old concept and performs comparably to retraining.}
\label{tab:targeted_intervention_app}
\resizebox{\linewidth}{!}{%
\scriptsize
\setlength{\tabcolsep}{5pt}
\begin{tabular}{l|l|c}
\toprule
\textbf{Method} & \textbf{Target Concept for Intervention} & \textbf{Avg. Label Acc. ($\uparrow$, \%)} \\
\midrule
Baseline & None & 72.97 \\
CABM edited & Random old concept & 73.06 \\
Retrain & Newly added concept & 73.07 \\

CABM edited & Newly added concept & \textbf{73.11} \\
\bottomrule
\end{tabular}%
}

\end{table}

\paragraph{Robustness to irrelevant concepts.}
To test robustness to irrelevant concept insertion, we add a pure random binary concept to SkinCon.
CABM assigns a near-zero weight to this irrelevant concept in the label predictor, and the overall disease accuracy remains stable.

\begin{table}[!t]
\centering
\caption{Irrelevant concept insertion on SkinCon. CABM suppresses the effect of a pure random noise concept.}
\label{tab:irrelevant_concept_app}
\resizebox{\linewidth}{!}{%
\scriptsize
\setlength{\tabcolsep}{5pt}
\begin{tabular}{l|l|cc}
\toprule
\textbf{Setup} & \textbf{Added Concept Type} & \textbf{Label Acc. ($\uparrow$, \%)} & \textbf{Assigned Label-Head Weight} \\
\midrule
Original CBM & None & 72.97 & -- \\

CABM & Pure random noise & 72.94 & 0.002 \\
\bottomrule
\end{tabular}%
}

\end{table}

\paragraph{Ridge vs. softmax label heads.}
The main experiments use a softmax label head.
To validate the ridge-head derivation, we replace the softmax predictor with a ridge regression head on SkinCon.
Disease labels are converted to one-hot targets and optimized with MSE.

\begin{table}[!t]
\centering
\caption{Label-head ablation on SkinCon. Ridge regression is faster but slightly less accurate than the default softmax head.}
\label{tab:ridge_softmax_app}
\resizebox{0.8\linewidth}{!}{%
\scriptsize
\setlength{\tabcolsep}{5pt}
\begin{tabular}{l|cc}
\toprule
\textbf{Label Predictor Head} & \textbf{Label Acc. ($\uparrow$, \%)} & \textbf{Runtime ($\downarrow$, s)} \\
\midrule
Ridge regression & 71.85 & \textbf{26.77} \\

Softmax & \textbf{73.01} & 32.15 \\
\bottomrule
\end{tabular}%
}

\end{table}

\FloatBarrier

\subsection{Sequential Concept Addition}
\label{app:sequential_exp}

We conduct a sequential editing experiment on CUB to simulate a realistic user workflow.
In this setting, the model receives semantic concept groups one by one.
We sequentially append five groups in the following order:
\textit{Bill Shape}, \textit{Wing Color}, \textit{Tail Pattern}, \textit{Upperparts Color}, and \textit{Underparts Color}.

We evaluate CABM against retraining at every addition step.
Table~\ref{tab:cub_sequential_app} reports label accuracy and stage-level runtime.
Retraining achieves marginally higher accuracy because it globally re-optimizes the expanded model.
However, this comes at a prohibitive computational cost.
CABM reaches 82.04\% after the final step, close to 82.10\% for retraining, while reducing the final stage-level update time from 14144 seconds to 393 seconds.
This confirms that CABM enables continuous concept-space maintenance without repeated full retraining.

\begin{table}[!t]
\centering
\caption{Sequential concept addition on CUB-200. We sequentially add five semantic concept groups and report label accuracy and stage-level runtime. CABM achieves competitive accuracy with substantially lower stage-level update time.}
\label{tab:cub_sequential_app}
\resizebox{\linewidth}{!}{%
\scriptsize
\setlength{\tabcolsep}{4pt}
\begin{tabular}{l|cc|cc|c}
\toprule
\multirow{2}{*}{\textbf{Sequential Addition Step}} 
& \multicolumn{2}{c|}{\textbf{Label Accuracy ($\uparrow$, \%)}} 
& \multicolumn{2}{c|}{\textbf{Stage Runtime ($\downarrow$, s)}} 
& \multirow{2}{*}{\textbf{Speedup}} \\
\cmidrule(lr){2-3}
\cmidrule(lr){4-5}
& Retrain & CABM & Retrain & CABM & \\
\midrule
Step 1: + \textit{Bill Shape}        & \textbf{73.27} & 72.81 & 11152 & \textbf{145} & $76.9\times$ \\
Step 2: + \textit{Wing Color}        & \textbf{76.60} & 76.18 & 12307 & \textbf{192} & $64.1\times$ \\
Step 3: + \textit{Tail Pattern}      & \textbf{79.12} & 78.45 & 13058 & \textbf{297} & $44.0\times$ \\
Step 4: + \textit{Upperparts Color}  & \textbf{80.95} & 80.53 & 12140 & \textbf{338} & $35.9\times$ \\
Step 5: + \textit{Underparts Color}  & \textbf{82.10} & 82.04 & 14144 & \textbf{393} & $36.0\times$ \\
\bottomrule
\end{tabular}%
}

\end{table}

\FloatBarrier

\clearpage
\section{Supplementary Concept-Augmentation Experiments}
\label{rev:additional}

This section reports additional comparisons of concept addition, update cost,
representation quality, and sequential behavior. We distinguish label accuracy
$L$, accuracy over all available concepts $C$, and accuracy over only the added
concepts $C_{\mathrm{new}}$. Accuracy values are percentages and update times
are seconds. The statistical unit is stated for each experiment. Across-setting
variation, variation across training seeds, and changes along an addition
sequence measure different properties.

\subsection{An ECBM-Inspired Insertion Baseline}
\label{rev:ecbm_add}

Editable CBMs discuss concept insertion as a possible extension while developing
concept-level removal~\citep{hueditable}. We construct an insertion adaptation,
ECBM-Add, to compare the choices used to estimate a new concept predictor.
The adaptation appends affine predictors whose feature weights and biases start
at zero. It recomputes EK-FAC on the regularized new-concept BCE objective and
takes one damped step without clipping the concept update. CABM instead uses
the concept-conditional initialization in Eq.~\ref{eq:concept_init} and an
explicit concept-update radius. Table~\ref{rev:ecbm_add_protocol} summarizes
the comparison.

\begin{table}[htbp]
\centering
\caption{Concept-predictor choices in the ECBM-Add adaptation and CABM.}
\label{rev:ecbm_add_protocol}
\footnotesize
\setlength{\tabcolsep}{4pt}
\renewcommand{\arraystretch}{1.14}
\begin{tabular}{p{0.22\linewidth}p{0.34\linewidth}p{0.34\linewidth}}
\toprule
Choice & ECBM-Add & CABM \\
\midrule
Feature weights & Zero initialization & Scaled positive-minus-negative feature means \\
Concept bias & Zero initialization & Log odds of training concept prevalence \\
Objective & Regularized new-concept BCE & Same objective \\
Curvature & EK-FAC at the zero initializer & EK-FAC at the conditional initializer \\
Concept step & One damped step, no clipping & One damped step with a radius limit \\
Label-head control & Update only the new softmax coefficients & Same update \\
\bottomrule
\end{tabular}
\end{table}

Both methods use the same frozen encoder and old concept predictors. Their
shared label-head routine keeps the old coefficients and bias fixed, starts
the new coefficients at zero, and applies one damped, radius-limited correction
to those coefficients. Thus, this comparison isolates the concept-predictor
design under a common downstream update.

\begin{table}[htbp]
\centering
\caption{CUB wing-color addition: six concepts are added to a 106-concept
base. Entries are mean $\pm$ SD across three independent base-model seeds.
Concept thresholds are selected per concept on validation data after editing.}
\label{rev:ecbm_add_results}
\footnotesize
\setlength{\tabcolsep}{4pt}
\begin{tabular}{lrrrr}
\toprule
Method & $L\uparrow$ & $C\uparrow$ & $C_{\mathrm{new}}\uparrow$ & $T\downarrow$ \\
\midrule
Original model & $78.72\pm0.166$ & $96.48\pm0.036$ & -- & -- \\
Full retraining & $80.51\pm0.489$ & $96.70\pm0.190$ & $95.35\pm1.574$ & $8795.00\pm1134.643$ \\
ECBM-Add & $79.94\pm0.152$ & $96.62\pm0.036$ & $94.64\pm0.171$ & $277.09\pm5.801$ \\
CABM & $80.65\pm0.147$ & $96.67\pm0.033$ & $95.31\pm0.156$ & $186.00\pm5.273$ \\
\bottomrule
\end{tabular}
\end{table}

All methods start from matched base models. The original model's $C$ covers
106 outputs; the expanded models' $C$ covers 112. Recalibrating old thresholds
can change their binary accuracy without changing the frozen scores.
Editing time includes feature extraction, concept fitting, and the head update.
Retraining time includes all-parameter training and validation. Both exclude
base-model training and final test evaluation. In Table~\ref{rev:ecbm_add_results},
CABM has a $0.71$ percentage-point label-accuracy advantage and a $0.67$-point
new-concept advantage over this adaptation. The mean update times are
$186.00$ and $277.09$ seconds, respectively. These comparisons concern the
specified adaptation and downstream control.

\FloatBarrier
\subsection{Variation Across Concept-Addition Settings}
\label{rev:setting_variation}

We separate concept selection from training-seed variation. For each addition
setting, we first average the measured metric over its training seeds. We then
compute the mean and sample standard deviation across these setting-level
averages. The sample SD uses the number of settings minus one in its
denominator. Table~\ref{rev:setting_counts} states the number of settings and
seeds. In particular, three concept sets with three seeds per set represent
nine runs but only three setting-level observations. Different AwA2 addition
sizes are summarized separately.

\begin{table}[htbp]
\centering
\caption{Units used in the across-setting summary. $t$ is the number of added
concepts, $M$ is the number of concept sets, and $S$ is the number of independent
base-model seeds per set.}
\label{rev:setting_counts}
\footnotesize
\begin{tabular}{lrrr}
\toprule
Dataset & $t$ & $M$ & $S$ \\
\midrule
SkinCon & 1 & 22 & 5 \\
Derm7pt & 1 & 7 & 5 \\
CUB, semantic groups & 3--6 & 3 & 3 \\
CelebA & 2 & 3 & 1 \\
AwA2 & 5 & 3 & 3 \\
AwA2 & 10 & 3 & 3 \\
AwA2 & 15 & 3 & 3 \\
\bottomrule
\end{tabular}
\end{table}

\begin{table}[htbp]
\centering
\caption{Mean $\pm$ across-setting SD after averaging seeds within each
setting. These SDs describe concept-set variation, not the SD across all
individual runs. $T$ is update time in seconds.}
\label{rev:across_settings}
\footnotesize
\setlength{\tabcolsep}{3pt}
\begin{tabular}{llrrrr}
\toprule
Dataset ($t$) & Method & $L\uparrow$ & $C\uparrow$ & $C_{\mathrm{new}}\uparrow$ & $T\downarrow$ \\
\midrule
SkinCon (1) & Retraining & $72.99\pm0.352$ & $87.79\pm0.597$ & $86.53\pm0.659$ & $346.10\pm81.322$ \\
& CABM & $73.01\pm0.395$ & $89.33\pm0.771$ & $89.54\pm0.918$ & $32.15\pm2.196$ \\
Derm7pt (1) & Retraining & $80.23\pm0.665$ & $74.70\pm2.175$ & $74.35\pm2.205$ & $343.00\pm103.152$ \\
& CABM & $80.55\pm0.843$ & $74.96\pm1.975$ & $75.37\pm2.109$ & $27.70\pm0.525$ \\
CUB (3--6) & Retraining & $81.35\pm0.777$ & $96.72\pm0.020$ & $95.53\pm0.409$ & $11931.00\pm2900.379$ \\
& CABM & $81.34\pm0.642$ & $96.70\pm0.026$ & $95.51\pm0.410$ & $194.00\pm9.713$ \\
CelebA (2) & Retraining & $42.78\pm0.610$ & $53.54\pm0.520$ & $65.77\pm6.974$ & $1452.00\pm43.361$ \\
& CABM & $43.66\pm0.320$ & $56.77\pm0.483$ & $68.15\pm6.489$ & $46.80\pm0.043$ \\
AwA2 (5) & Retraining & $90.20\pm0.198$ & $97.73\pm0.088$ & $95.46\pm1.764$ & $6291.00\pm9.623$ \\
& CABM & $90.15\pm0.137$ & $97.52\pm0.037$ & $94.97\pm2.205$ & $331.60\pm0.507$ \\
AwA2 (10) & Retraining & $90.18\pm0.198$ & $97.40\pm0.060$ & $95.22\pm1.113$ & $7218.00\pm7.559$ \\
& CABM & $90.13\pm0.137$ & $97.50\pm0.026$ & $95.38\pm1.221$ & $402.30\pm0.421$ \\
AwA2 (15) & Retraining & $90.21\pm0.197$ & $97.71\pm0.036$ & $96.04\pm0.641$ & $8080.00\pm6.675$ \\
& CABM & $90.16\pm0.137$ & $97.58\pm0.019$ & $95.80\pm0.772$ & $452.00\pm0.373$ \\
\bottomrule
\end{tabular}
\end{table}

The mean label accuracies in Table~\ref{rev:across_settings} are close to the
retraining references, while the update costs are lower. The table also shows
that new-concept variation can be larger than variation in the all-concept
average. These SDs describe variation across concept sets.

\FloatBarrier
\subsection{Large Concept-Set Expansion and Update Cost}
\label{rev:large_expansion}

We evaluate two CUB settings: a 32-concept base with 80 additions in ten batches
of eight, and a 48-concept base with 64 additions in eight batches of eight.
Each setting uses three independent base-model seeds and one insertion order
per seed. CABM, Probe-LR, and Diagonal use the same frozen features and a final
full classification-head refit. This additional refit optimizes both old and
new classification coefficients and the bias on the fixed expanded concept
inputs. It is a different scope from the default CABM head update, which changes
only the new coefficients. The encoder and all concept predictors remain frozen
during the full-head refit.

\begin{table}[htbp]
\centering
\caption{Large CUB expansions with a final full-head refit. $C_{\mathrm{new}}$
uses a fixed threshold of 0.5. Diagonal$^{*}$ reuses CABM settings as a curvature
replacement; the unstarred Diagonal is independently tuned.}
\label{rev:large_accuracy}
\footnotesize
\setlength{\tabcolsep}{7pt}
\begin{tabular}{llrr}
\toprule
Expansion & Method & $L\uparrow$ & $C_{\mathrm{new}}\uparrow$ \\
\midrule
$32\rightarrow112$ & CABM & 79.08 & 95.49 \\
& Probe-LR & 78.59 & 95.00 \\
& Diagonal$^{*}$ & 78.67 & 95.24 \\
& Full-model retraining & 79.40 & 95.67 \\
\midrule
$48\rightarrow112$ & CABM & 80.05 & 95.90 \\
& Probe-LR & 79.88 & 95.68 \\
& Diagonal & 78.72 & 94.67 \\
& Full-model retraining & 80.11 & 96.83 \\
\bottomrule
\end{tabular}
\end{table}

\begin{table}[htbp]
\centering
\caption{Update time for the large expansions (seconds). Concept fitting
includes initialization and curvature construction. Cached and image-based
times include intermediate edits and the final full-head refit using the selected configurations. Speedup divides Probe-LR image-based time by
the method's image-based time. A dash denotes an unreported component.}
\label{rev:large_time}
\footnotesize
\setlength{\tabcolsep}{4pt}
\begin{tabular}{llrrrr}
\toprule
Expansion & Method & Concept fit & Cached & From images & Speedup \\
\midrule
$32\rightarrow112$ & CABM & 35.54 & 74.64 & 252.47 & $1.60\times$ \\
& Probe-LR & 203.21 & 224.97 & 402.80 & $1.00\times$ \\
& Diagonal$^{*}$ & -- & 58.38 & 236.21 & $1.71\times$ \\
\midrule
$48\rightarrow112$ & CABM & 35.88 & 63.72 & 241.55 & $1.39\times$ \\
& Probe-LR & 134.13 & 158.16 & 335.99 & $1.00\times$ \\
& Diagonal & -- & 51.11 & 228.94 & $1.47\times$ \\
\bottomrule
\end{tabular}
\end{table}

Full-model retraining takes $15979.91$ seconds for $32\rightarrow112$ and
$8907.98$ seconds for $48\rightarrow112$. Those times additionally include
initialization, validation, and checkpoint saving, and exclude final test
evaluation. We therefore do not calculate a strictly matched retraining
speedup from Table~\ref{rev:large_time}.

In the $48\rightarrow112$ setting, CABM and Diagonal each use 60 validation
candidates per batch, or 480 in total. CABM increases label accuracy by
$1.33$ percentage points and new-concept accuracy by $1.23$ points relative
to the independently tuned Diagonal. Its image-based update time is
$241.55$ seconds, compared with $228.94$ seconds for Diagonal. This setting
shows a quality gain at an additional update cost.

\paragraph{Scaling from a common base.}
Tables~\ref{rev:scaling_quality} and~\ref{rev:scaling_time} keep the 32-concept
base fixed and vary the length of its addition sequence. Each point includes
the stated prefix and a final full-head refit. This isolates addition scale
from the change in initial concept coverage between the two endpoint settings.

\begin{table}[htbp]
\centering
\caption{New-concept accuracy and concept-fitting time as the addition prefix
grows from the same 32-concept CUB base. Concept accuracy uses threshold 0.5;
fitting time includes initialization and curvature construction.}
\label{rev:scaling_quality}
\footnotesize
\setlength{\tabcolsep}{7pt}
\begin{tabular}{rrrrr}
\toprule
Added & \multicolumn{2}{c}{$C_{\mathrm{new}}$ (\%)} & \multicolumn{2}{c}{Concept fitting (s)} \\
\cmidrule(lr){2-3}\cmidrule(lr){4-5}
concepts & CABM & Probe-LR & CABM & Probe-LR \\
\midrule
8 & 94.55 & 94.50 & 20.98 & 20.32 \\
16 & 94.71 & 94.58 & 22.60 & 40.64 \\
32 & 94.95 & 94.76 & 25.84 & 81.28 \\
48 & 95.41 & 94.94 & 29.07 & 121.92 \\
64 & 95.37 & 94.90 & 32.31 & 162.56 \\
80 & 95.49 & 95.00 & 35.54 & 203.21 \\
\bottomrule
\end{tabular}
\end{table}

\begin{table}[htbp]
\centering
\caption{Image-based total update time for the same prefixes, including the
final full-head refit using the same selected update configurations.}
\label{rev:scaling_time}
\footnotesize
\setlength{\tabcolsep}{10pt}
\begin{tabular}{rrrr}
\toprule
Added concepts & CABM (s) & Probe-LR (s) & Speedup \\
\midrule
8 & 206.89 & 205.13 & $0.99\times$ \\
16 & 210.91 & 226.95 & $1.08\times$ \\
32 & 219.74 & 270.70 & $1.23\times$ \\
48 & 229.61 & 314.60 & $1.37\times$ \\
64 & 240.52 & 358.63 & $1.49\times$ \\
80 & 252.47 & 402.80 & $1.60\times$ \\
\bottomrule
\end{tabular}
\end{table}

For eight additions, the two total times are close and CABM is slightly slower.
The measured speed advantage grows over the longer prefixes, reaching
$1.60\times$ after 80 additions. This is the observed range for the stated
base, update procedure, and timing scope.

\subsection{Encoder Quality and Frozen-Representation Diagnostics}
\label{rev:representation}

The base CUB models exclude the held-out concept outputs and their labels from
the base-training loss. Pretraining and task supervision can nevertheless
encode useful information about those concepts. We examine this distinction
using the same six wing-color concepts and an ImageNet-pretrained Inception-v3
encoder with 2048-dimensional features.

The early encoder is the checkpoint after ten base-training epochs; the mature
encoder is the selected checkpoint at epoch 170 from the same run. Neither was
trained with the six new concept labels. The adapted encoder starts from the
early checkpoint and receives the new concept supervision while its
representation is allowed to change. We freeze each encoder and fit CABM,
a converged linear probe, and a nonlinear MLP probe. All methods within a
condition share the same features and data split.

\begin{table}[htbp]
\centering
\caption{Representation-quality comparison for one independent base-model
seed. All concept metrics cover the same six added concepts; concept accuracy
and balanced accuracy (BA) use threshold 0.5. Label accuracy uses an additional
full classification-head refit for all methods.}
\label{rev:representation_results}
\footnotesize
\setlength{\tabcolsep}{5pt}
\begin{tabular}{llrrrrr}
\toprule
Encoder & Method & $L$ & $C_{\mathrm{new}}$ & BA & AUROC & BCE $\downarrow$ \\
\midrule
Early, epoch 10 & CABM & 75.30 & 94.23 & 90.41 & 97.01 & 0.176 \\
& Probe-LR & 73.84 & 94.43 & 90.28 & 97.45 & 0.234 \\
& MLP probe & 74.85 & 94.25 & 89.40 & 97.51 & 0.152 \\
\midrule
Mature, epoch 170 & CABM & 81.52 & 95.31 & 92.01 & 97.78 & 0.153 \\
& Probe-LR & 81.22 & 95.98 & 93.15 & 98.32 & 0.132 \\
& MLP probe & 81.36 & 95.81 & 92.82 & 98.31 & 0.120 \\
\midrule
Adapted from epoch 10 & CABM & 82.27 & 95.67 & 93.59 & 97.51 & 0.149 \\
& Probe-LR & 81.90 & 96.23 & 93.38 & 98.40 & 0.144 \\
& MLP probe & 82.05 & 96.11 & 93.03 & 98.48 & 0.112 \\
\bottomrule
\end{tabular}
\end{table}

The concept update in this comparison follows the stated CABM settings,
including the default concept-update radius $r_g=0.1$; the extra full-head
refit is reported explicitly. The linear methods share the concept objective
and regularization. The matched probe reaches $94.43\%$ new-concept accuracy
on early features, $95.98\%$ on mature features, and $96.23\%$ on adapted
features. CABM is $0.20$ percentage points below the probe on early features.
These measurements distinguish the quality supported by a representation from
the gap associated with one local correction.

\paragraph{Validation-based next-step decisions.}
\label{rev:routing}
We also restrict the new readout to training-set PCA features with 64, 16,
or 4 dimensions, using centered full features as a control. These dimensions
refer to feature access, not the number of added concepts. The old concept
pathway retains full original features within each encoder condition.
The PCA study is separate from the full-feature comparison in
Table~\ref{rev:representation_results}.

One validation subset selects model settings; a disjoint subset chooses a
next step for each concept. The rule tests CABM, linear Probe-LR, and the MLP
in that order and selects the first whose balanced accuracy reaches the
specified target. If none does, it flags the representation for review.
The decision is fixed before test evaluation. The adapted encoder is a
reference and does not select the route.

\begin{table}[htbp]
\centering
\caption{Validation-based decisions and their test outcomes. Each row covers
48 concept-condition observations: two non-adapted encoders, four feature
conditions, and six concepts. Counts share concepts and models and are not
independent training runs. BA uses a fixed probability threshold of 0.5.}
\label{rev:routing_results}
\footnotesize
\setlength{\tabcolsep}{4pt}
\begin{tabular}{rrrrrrrr}
\toprule
\shortstack{BA target\\(\%)} & CABM & Probe & MLP & Review &
\shortstack{Test pass /\\accepted} & \shortstack{Test fail /\\accepted} &
\shortstack{False alarms /\\review} \\
\midrule
80 & 26 & 7 & 4 & 11 & $36/37$ & $1/37$ & $2/11$ \\
85 & 21 & 8 & 2 & 17 & $31/31$ & $0/31$ & $1/17$ \\
90 & 9 & 4 & 2 & 33 & $14/15$ & $1/15$ & $4/33$ \\
95 & 2 & 0 & 0 & 46 & $0/2$ & $2/2$ & $0/46$ \\
\bottomrule
\end{tabular}
\end{table}

A false alarm occurs when a tested frozen readout meets the target on test
despite a validation review flag. The targets in Table~\ref{rev:routing_results}
are operating points rather than universal quality standards. All four are
reported, including the failures at the strictest target. Improving the linear
solve, using a nonlinear readout, restoring full feature access, and updating
the encoder address different possible limits. These diagnostics suggest a
next step; a failed probe does not prove that no useful information exists in
the original representation.

\subsection{Concept Preservation and Downstream Drift Along a Sequence}
\label{rev:sequential_preservation}

We follow a fixed CUB sequence from 32 to 112 concepts, adding eight concepts
per round. Results use three independent base-model seeds and one insertion
order per seed. Table~\ref{rev:sequential_concepts} keeps the original set
fixed, evaluates each new batch separately, and reports all concepts added so
far. The last metric can change as the set grows even when every earlier
predictor is unchanged. Thresholds are retained after each concept is learned.

\begin{table}[htbp]
\centering
\caption{Concept accuracy during sequential CUB addition. Entries are mean
$\pm$ SD across the three independent seeds for the same sequence. The
original set always contains the same 32 concepts. Previously learned score
changes and prediction flip rates are zero at the reported precision throughout.}
\label{rev:sequential_concepts}
\footnotesize
\setlength{\tabcolsep}{6pt}
\begin{tabular}{rrrrr}
\toprule
Step & Added & Original concepts & Current new batch & All added concepts \\
\midrule
0 & 0 & $96.13\pm0.105$ & -- & -- \\
1 & 8 & $96.13\pm0.105$ & $94.55\pm0.286$ & $94.55\pm0.286$ \\
2 & 16 & $96.13\pm0.105$ & $94.87\pm0.270$ & $94.71\pm0.197$ \\
3 & 24 & $96.13\pm0.105$ & $95.23\pm0.251$ & $94.88\pm0.156$ \\
4 & 32 & $96.13\pm0.105$ & $95.14\pm0.256$ & $94.95\pm0.134$ \\
5 & 40 & $96.13\pm0.105$ & $96.51\pm0.183$ & $95.26\pm0.113$ \\
6 & 48 & $96.13\pm0.105$ & $96.18\pm0.201$ & $95.41\pm0.100$ \\
7 & 56 & $96.13\pm0.105$ & $95.36\pm0.244$ & $95.40\pm0.093$ \\
8 & 64 & $96.13\pm0.105$ & $95.14\pm0.255$ & $95.37\pm0.088$ \\
9 & 72 & $96.13\pm0.105$ & $96.29\pm0.195$ & $95.47\pm0.081$ \\
10 & 80 & $96.13\pm0.105$ & $95.67\pm0.228$ & $95.49\pm0.077$ \\
\bottomrule
\end{tabular}
\end{table}

Each binary concept uses its own sigmoid output. Adding a new predictor
therefore does not renormalize the old concept scores. The downstream softmax
can still change task probabilities and the effects of interventions. The
default sequential update fixes old classification coefficients, so their
additive logit contributions are retained. A full-head refit also changes old
classification coefficients and has a larger scope.

\begin{table}[htbp]
\centering
\caption{Prediction changes in the same sequence. $K_{\mathrm{prev}}$ is KL
from the previous model and $K_0$ is KL from the initial model. For the full-head
row, the preceding reference is the endpoint before refitting.}
\label{rev:sequential_prediction}
\footnotesize
\setlength{\tabcolsep}{5pt}
\begin{tabular}{rlrrrr}
\toprule
Added & Head update & $L$ & $C_{\mathrm{new}}$ & $K_{\mathrm{prev}}$ & $K_0$ \\
\midrule
0 & Original model & 74.25 & -- & -- & 0 \\
8 & Default sequential & 74.42 & 94.55 & 0.000004 & 0.000004 \\
16 & Default sequential & 74.43 & 94.71 & 0.000005 & 0.000013 \\
24 & Default sequential & 74.54 & 94.88 & 0.000005 & 0.000025 \\
32 & Default sequential & 74.62 & 94.95 & 0.000004 & 0.000041 \\
40 & Default sequential & 74.61 & 95.26 & 0.000005 & 0.000064 \\
48 & Default sequential & 74.61 & 95.41 & 0.000004 & 0.000085 \\
56 & Default sequential & 74.69 & 95.40 & 0.000004 & 0.000111 \\
64 & Default sequential & 74.80 & 95.37 & 0.000004 & 0.000143 \\
72 & Default sequential & 74.89 & 95.47 & 0.000003 & 0.000160 \\
80 & Default sequential & 74.93 & 95.49 & 0.000003 & 0.000181 \\
80 & Final full-head refit & 79.08 & 95.49 & 0.545853 & 0.559322 \\
\bottomrule
\end{tabular}
\end{table}

For intervention analysis, we set one concept to one versus zero while holding
the remaining inputs fixed. We measure the change in this class-probability
effect using $L_1$ distance summed over the 200 class probabilities. The
original cohort is compared with the initial model; later cohorts are compared
with the model at their addition. Table~\ref{rev:sequential_intervention}
reports cohort averages and the 95th percentile over test-image and previously
learned concept pairs. The samples and normalization are fixed across stages.
This class-summed metric is distinguished from a per-class-normalized distance.

\begin{table}[htbp]
\centering
\caption{Class-summed $L_1$ intervention-effect drift. $D_{\mathrm{orig}}$
covers original concepts and $D_{\mathrm{added}}$ covers previously added
concepts. The 95th percentile uses image--concept pairs. Score changes remain
zero at the reported precision, including after the full-head refit.}
\label{rev:sequential_intervention}
\footnotesize
\setlength{\tabcolsep}{6pt}
\begin{tabular}{rlrrr}
\toprule
Added & Head update & $D_{\mathrm{orig}}$ & $D_{\mathrm{added}}$ & 95th percentile \\
\midrule
0 & Original model & 0 & -- & -- \\
8 & Default sequential & 0.000773 & -- & 0.002317 \\
16 & Default sequential & 0.001371 & 0.000003 & 0.003800 \\
24 & Default sequential & 0.001932 & 0.000004 & 0.005004 \\
32 & Default sequential & 0.002482 & 0.000005 & 0.006046 \\
40 & Default sequential & 0.003133 & 0.000006 & 0.007215 \\
48 & Default sequential & 0.003661 & 0.000007 & 0.007999 \\
56 & Default sequential & 0.004266 & 0.000008 & 0.008871 \\
64 & Default sequential & 0.004837 & 0.000008 & 0.009597 \\
72 & Default sequential & 0.005051 & 0.000008 & 0.009582 \\
80 & Default sequential & 0.005308 & 0.000008 & 0.009646 \\
80 & Final full-head refit & 0.291436 & 0.101191 & 0.530788 \\
\bottomrule
\end{tabular}
\end{table}

The measured probability and intervention changes accumulate despite preserved
concept scores. The full-head refit produces a larger downstream change than
the default sequence. The single-step intervention bound applies to the
default update with fixed old coefficients; it does not provide a uniform
bound for arbitrary sequence lengths or the full-head refit.

\subsection{Contribution of the Added Medical Concept Pathway}
\label{rev:medical_pathway}

We compare the edited model with its new pathway disabled and with a
ground-truth concept intervention. These controls use the same edited
checkpoint and fixed head within each setting. Under the default head,
disabling the new connections restores the base prediction because the old
coefficients and bias are unchanged. The random-old-concept control corrects
the same number of concepts and uses one specified old-concept choice per
setting. The results cover 22 SkinCon additions and seven Derm7pt additions,
with five independent seeds.

\begin{table}[htbp]
\centering
\caption{Label accuracy and point changes relative to CABM without
intervention. Changes are percentage points.}
\label{rev:medical_pathway_results}
\footnotesize
\setlength{\tabcolsep}{5pt}
\begin{tabular}{lrrrr}
\toprule
Evaluation & \multicolumn{2}{c}{SkinCon} & \multicolumn{2}{c}{Derm7pt} \\
\cmidrule(lr){2-3}\cmidrule(lr){4-5}
& $L$ & Change & $L$ & Change \\
\midrule
Original base model & 72.97 & $-0.04$ & 80.24 & $-0.31$ \\
CABM, no intervention & 73.01 & 0 & 80.55 & 0 \\
CABM, new pathway disabled & 72.97 & $-0.04$ & 80.24 & $-0.31$ \\
CABM, ground-truth new concept & 73.11 & $+0.10$ & 80.79 & $+0.24$ \\
CABM, ground-truth random old concept & 73.06 & $+0.05$ & 80.67 & $+0.12$ \\
\bottomrule
\end{tabular}
\end{table}

The new pathway has a small measured effect on average label accuracy, and
correcting its concept value provides an intervention point. The irrelevant
concept control in Table~\ref{tab:irrelevant_concept_app} provides a separate
check: a random binary concept receives a reported label-head weight of
$0.002$, while label accuracy is $72.94\%$ versus $72.97\%$ before addition.
These results complement concept-prediction accuracy by examining how the
added pathway is used downstream.

\FloatBarrier

\end{document}